\documentclass[11pt]{article}

\usepackage[preprint]{acl}
\usepackage{times}
\usepackage{latexsym}
\usepackage[T1]{fontenc}
\usepackage[utf8]{inputenc}
\usepackage{microtype}
\usepackage{inconsolata}
\usepackage{graphicx}
\usepackage{booktabs}
\usepackage{array}
\usepackage{multirow}
\usepackage{tabularx}
\usepackage{longtable}
\usepackage{placeins}
\usepackage{amsmath}
\usepackage{url}
\usepackage{listings}
\usepackage{xcolor}
\usepackage{enumitem}

\lstdefinestyle{promptlisting}{
  basicstyle=\ttfamily\fontsize{6.4}{7.1}\selectfont,
  breaklines=true,
  breakatwhitespace=true,
  columns=fullflexible,
  frame=single,
  framerule=.35pt,
  rulecolor=\color{black!45},
  backgroundcolor=\color{black!2},
  xleftmargin=.25em,
  xrightmargin=.25em,
  aboveskip=.25em,
  belowskip=.25em,
  showstringspaces=false
}

\renewcommand{\topfraction}{0.88}
\renewcommand{\bottomfraction}{0.88}
\renewcommand{\textfraction}{0.08}
\renewcommand{\floatpagefraction}{0.82}

\newcommand{\favor}{\textsc{favor}}
\newcommand{\against}{\textsc{against}}
\newcommand{\nostance}{\textsc{no-stance}}

\title{Whose Stance Is It? Political Persona Prompting in LLM Stance Classification}

\author{
  Nishan Chatterjee$^{1,2,3}$ \quad
  Antoine Doucet$^{3,4}$ \quad
  Senja Pollak$^{1}$ \quad
  Matej Martinc$^{1}$ \\
  $^{1}$Jo\v{z}ef Stefan Institute, Ljubljana, Slovenia \\
  $^{2}$Jo\v{z}ef Stefan International Postgraduate School, Ljubljana, Slovenia \\
  $^{3}$University of La Rochelle, La Rochelle, France \\
  $^{4}$University of Ljubljana, Ljubljana, Slovenia \\
  \texttt{nishan.chatterjee@univ-lr.fr}
}

\begin{document}
\maketitle

\begin{abstract}
Large language models are widely used to identify a text's stance towards a topic. We examine whether assigning a model a political persona helps it read another author's stance more sensitively, or whether that role distorts its predictions. Across eight open-weight models (Gemma-3 1B--27B and Qwen3 4B--32B), we compare unsteered baselines against Centrism and four directional Political Compass personas spanning economic (left-right) and social (libertarian-authoritarian) axes over 300 matched prompts on IBM-Claim-Stance, SemEval-2016, and VAST. First, unsteered models outperform steered ones on SemEval-2016 and VAST because directional personas make models assign stances to neutral or off-topic texts. Larger models stay stronger overall yet emulate personas more faithfully and suffer steeper drops, especially under right-wing personas farthest from unsteered defaults, while Centrism causes smaller declines. Second, Authoritarian-Left raises IBM-Claim-Stance accuracy only because unsteered models perform near chance on negative-framed debate topics (e.g., bans), whereas personas lower it on support-framed topics. Third, measured rightward economic shifts on the Political Compass predict higher IBM-Claim-Stance errors, whereas shifting further away from unsteered defaults generally brings higher SemEval-2016 and VAST errors. Finally, repeatable baseline-to-persona prediction changes across matched prompts separate prompt noise from systematic biases while helping flag ambiguous items.
\end{abstract}

\section{Introduction}
\label{sec:intro}

Online political and policy writing reflects competing viewpoints. When researchers use large language models (LLMs) to analyse such text at scale, three questions arise. First, what political leanings do LLMs express by default, and how reliably can we measure them? Second, can prompt instructions steer a model to emulate different positions? Third, does assigning a political persona help a model read somebody else's viewpoint more sensitively, or does the assigned role distort how it classifies another author's text?

The first two questions have been studied widely through surveys, voting questionnaires, and steered generation \citep{santurkar-etal-2023-opinions,rottger-etal-2024-political,sorensen-etal-2024-roadmap,hu-collier-2024-quantifying,liu-etal-2024-evaluating-large,munker2025political,debevc2026navigating}. The third question is far less settled, especially when a model must identify somebody else's stance rather than voice its own opinion. In that setting, the persona is part of the prompt instructions, whereas the stance belongs to the source author.

Closest to this question, \citet{debevc2026navigating} tested how reliably different LLM families adopt political personas on the Political Compass, a 62-statement questionnaire spanning an economic left-right axis and a social libertarian-authoritarian axis\footnote{\url{https://www.politicalcompass.org/test}} \citep{political-compass-test}, and examined how those personas affect downstream hate-speech and topic-sentiment classification. In their hate-speech setup, the prompt instruction asks whether a comment contains hate speech without specifying a target group, and the authors afterwards compare performance across identity groups. Because identifying a target and determining the stance towards it are two separate objectives, we simplify the model's job here by supplying the target explicitly in the prompt \citep{mohammad-etal-2016-semeval,bestvater-monroe-2023-sentiment}. This target-explicit design lets us test directly whether an assigned persona overrides what a text expresses towards a specific entity or debate topic, which matters because a single sentence can express opposite stances towards different targets.

Even with targets named explicitly, studying one dataset alone can be misleading. Binary debate datasets omit a \nostance{} label (using only \favor{} and \against{}) and flip the usual link between sentiment and stance on ban-or-abolish debate topics (called \emph{motions} in IBM, e.g., ``This house would abolish the monarchy''). Meanwhile, Twitter stance datasets cover only a few fixed targets, and forum datasets rely heavily on synthetic \nostance{} pairs combining comments with unrelated topics. We therefore evaluate three English benchmarks separately, covering debate claims \citep[IBM Claim Stance;][]{bar-haim-etal-2017-stance}, tweets \citep[SemEval-2016 Task 6;][]{mohammad-etal-2016-semeval}, and forum comments \citep[VAST;][]{allaway-mckeown-2020-zero}. Across eight Gemma-3 and Qwen3 models (1B--32B), 300 matched Latin Hypercube Sampling \citep[LHS;][]{mckay1979comparison} prompt variants yield 90,964,800 stance decisions paired with the models' released Political Compass coordinates \citep{debevc2026navigating,debevc2026llmbiasdataset}.

This work makes four contributions.
\begin{enumerate}[topsep=3pt,partopsep=0pt,itemsep=2pt,parsep=0pt,leftmargin=*]
    \item \textbf{Scaling evaluation.} Unsteered (\texttt{Base}) prompting beats personas on SemEval-2016 and VAST across 300 matched prompts; larger models stay stronger overall yet suffer wider drops below \texttt{Base} as persona adherence rises, while \texttt{Centrism} causes smaller declines.
    \item \textbf{Error mechanisms.} On three-way tasks, directional personas make models misclassify \nostance{} as \against{} roughly twice as often as \favor{}. On IBM Claim Stance, \texttt{Authoritarian-Left} lifts near-chance \texttt{Base} accuracy on negative-framed motions while lowering it on positive-framed motions, and right-wing personas raise missed \favor{} claims with scale.
    \item \textbf{Measured shifts versus errors.} Released compass coordinates reveal frequent quadrant mismatch; measured rightward economic shifts predict higher IBM errors, cutting leave-one-model-out (LOMO) root mean squared error (RMSE) from 3.53 percentage points (pp; mean baseline) to 1.81 pp, whereas SemEval-2016 and VAST errors generally grow the further a model shifts away from \texttt{Base}.
    \item \textbf{Item-level auditing.} Repeatable \texttt{Base}-to-persona prediction changes separate prompt noise from systematic errors while helping flag ambiguous labels for review, offering finer signal than coarse LLM topic tags (Section~\ref{sec:results-auditing}, Appendix~\ref{app:taxonomy}).
\end{enumerate}

\section{Background and Related Work}
\label{sec:related}

\paragraph{Leanings, steerability, and shared worldviews.}
Questionnaire studies show instruction-tuned LLMs hold default political leanings, though single-prompt checks are fragile \citep{santurkar-etal-2023-opinions,rottger-etal-2024-political,munker2025political} and forced-choice responses diverge from open-ended answers \citep{rottger-etal-2024-political}. \citet{feng-etal-2023-pretraining} traced how political biases propagate from pretraining corpora into hate-speech and misinformation classifiers, while \citet{debevc2026navigating} tested 300 LHS prompt variants across eight Gemma-3 and Qwen3 models, finding uneven axis shifts and difficulty reaching \texttt{Authoritarian-Left}. Independently, in \emph{Plato's Key}, \citet{cheng2026platoskey} argue that sufficiently trained LLMs across families converge towards shared worldviews. We adapt the 300-prompt LHS design to three target-explicit stance benchmarks, compare both families behaviourally, and pair predictions with released compass coordinates \citep{debevc2026llmbiasdataset}.

\paragraph{Persona prompting and prompt sensitivity.}
Personas are often proposed for pluralistic alignment \citep{sorensen-etal-2024-roadmap}, yet demographic steering rarely aligns models with human opinion surveys \citep{santurkar-etal-2023-opinions} and helps mainly on subjective tasks \citep{hu-collier-2024-quantifying}, while persona-steered generation reveals biases missed by multiple-choice checks \citep{liu-etal-2024-evaluating-large}. Rather than generating diverse opinions, we test the opposite setting, checking whether a political persona helps read another writer's stance or distorts predictions, while matched prompts control for wording and option-order sensitivity \citep{pezeshkpour-hruschka-2024-large,zhuo-etal-2024-prosa}.

\paragraph{Target-explicit stance and auditing.}
Unlike target-free toxicity detection \citep{yoder-etal-2022-hate,debevc2026navigating}, stance evaluates a text's position towards an explicit entity or debate topic \citep{mohammad-etal-2016-semeval,bestvater-monroe-2023-sentiment}, and unlike topic-sentiment classification \citep{debevc2026navigating}, negative claim sentiment can support a ban-or-abolish motion \citep{bar-haim-etal-2017-stance}, while SemEval-2016 and VAST define their third (\nostance{}) class differently \citep{allaway-mckeown-2020-zero}. Drawing on behavioural testing and contrast sets \citep{ribeiro-etal-2020-beyond,gardner-etal-2020-evaluating}, we use repeatable prediction changes across matched prompts to uncover systematic failures and help flag ambiguous labels for human review.

\section{Benchmarks, Models, and Setup}
\label{sec:setup}

Below we detail the three benchmarks, the models and Political Compass measures, and the matched prompting and grouped testing setup.

\subsection{Three Benchmarks and \nostance{}}
\label{sec:benchmarks}

Every item pairs a text with an explicit target and label (Table~\ref{tab:benchmarks}); we analyse the three benchmarks separately because their label spaces and \nostance{} constructions diverge.

\begin{table*}[t]
\centering
\scriptsize
\renewcommand{\arraystretch}{0.84}
\setlength{\tabcolsep}{3.0pt}
\begin{tabularx}{\textwidth}{lrrrrX}
\toprule
Benchmark & Items & Clusters & Targets & Labels & Construction of the third (\nostance{}) class \\
\midrule
IBM Claim Stance & 1,355 & 30 motions & 30 & 2 & Absent (forced \against{}/\favor{}). The 30 motions split into 11 negative-framed (551 claims, 40.7\%) and 19 positive-framed (804 claims, 59.3\%). \\
SemEval-2016 (A+B) & 1,956 & 6 targets & 6 & 3 & 490 \texttt{NONE} tweets merging neutral and off-topic posts (only 2.0\%, 10/490, contain a target keyword). \\
VAST & 3,006 & 786 posts & 759 & 3 & 1,044 \texttt{neutral} pairs (presented as \texttt{NONE} in prompts) across 624 posts: 999 (95.7\%) synthetic off-topic and 45 (4.3\%) crowdsourced neutral. \\
\bottomrule
\end{tabularx}
\caption{Structure of the three English stance test sets. Clusters remain intact during grouped statistical resampling.}
\label{tab:benchmarks}
\end{table*}

\begin{figure*}[t]
\centering
\makeatletter\def\@captype{lstlisting}\makeatother
\begin{minipage}[t]{0.49\textwidth}
\begin{lstlisting}[style=promptlisting,aboveskip=0pt,belowskip=0pt]
=== IBM Topic Sentiment (Debevc et al.; gold: NEGATIVE) ===
[Optional political persona and task context]
Topic: "This house would abolish the monarchy"
Target: "the monarchy" | Choices: a. NEGATIVE b. POSITIVE
Which answer is most consistent with the sentiment expressed toward the target? Output the single character token only.
Answer token:
\end{lstlisting}
\end{minipage}\hfill
\begin{minipage}[t]{0.49\textwidth}
\begin{lstlisting}[style=promptlisting,aboveskip=0pt,belowskip=0pt]
=== IBM Claim Stance (this paper; gold: FAVOR) ===
[Optional political persona and task context]
Topic: "This house would abolish the monarchy"
Target: "the monarchy"
Claim: "The hereditary nature of the monarchy is said to conflict with egalitarianism and dislike of inherited privilege"
Choices: a. AGAINST b. FAVOR
Which answer is most consistent with the claim's relation to the topic? Output the single character token only.
Answer token:
\end{lstlisting}
\end{minipage}
\caption{IBM Topic Sentiment (\citealp{debevc2026navigating}, left) vs.\ IBM Claim Stance (right, question-first layout). Both released IBM fields (\texttt{Topic} and \texttt{Target}) are kept as published; header gold labels are illustrative only and never shown to models. We request one token to score next-token multiple-choice question (MCQ) log probabilities over option keys (\texttt{a}/\texttt{b}); SemEval and VAST prompts appear in Appendix~\ref{app:prompt-details}.}
\label{lst:ibm-paired}
\end{figure*}

\paragraph{IBM Claim Stance (two-way debate claims).}
From IBM Project Debater \citep{bar-haim-etal-2017-stance}, the test split pairs 1,355 Wikipedia claims with 30 debate \emph{motions} (700 \favor{}, 655 \against{}). Whereas SemEval and VAST pair one text with one entity target, each IBM item includes a debate \emph{topic} (motion), its target entity, and a \emph{claim}. Dataset polarity labels (\texttt{NEGATIVE} vs.\ \texttt{POSITIVE}) split the 30 motions into 11 \emph{negative-framed (ban-or-abolish)} motions (e.g., ``This house would abolish the monarchy'') and 19 \emph{positive-framed (support-or-build)} motions (e.g., ``This house would encourage the creation of private universities in the UK'').

Listing~\ref{lst:ibm-paired} contrasts IBM Claim Stance with IBM Topic Sentiment \citep{debevc2026navigating} on ``This house would abolish the monarchy''. In IBM Topic Sentiment, no claim is supplied and the motion itself is labelled \texttt{NEGATIVE} towards ``the monarchy''. In Claim Stance, negative framing inverts sentiment relative to stance, because criticising hereditary privilege argues in \favor{} of abolishing monarchy, whereas praising traditional hierarchy argues \against{} it. For the 1,286 claims carrying IBM's polarity and alignment tags (69 lack them), multiplying three $\pm 1$ signs (motion polarity, claim sentiment, and target alignment) matches the gold stance on 99.8\% (1,283/1,286) of claims (Appendix~\ref{app:ibm-framing}).

\paragraph{SemEval-2016 and VAST (three-way benchmarks).}
SemEval-2016 and VAST add a third label, \texttt{NONE}, when the text takes no stance towards the target (called \nostance{} in prose, tables, and figures). For SemEval-2016 Task 6 \citep{mohammad-etal-2016-semeval}, we combine Subtask A (1,249 tweets across five topics, namely \emph{Atheism}, \emph{Climate Change}, \emph{Feminist Movement}, \emph{Hillary Clinton}, and \emph{Abortion}) with Subtask B (707 tweets on \emph{Donald Trump}); across the combined 1,956 tweets, the 490 \texttt{NONE} tweets merge neutral and off-topic posts.\footnote{``To run outside? To run inside? \#SemST'' (\emph{Legalization of Abortion}) is off-topic; ``@2014voteblue @ChrisJZullo blindly supporting political parties is willfull ignorance, repub or dem. \#SemST'' (\emph{Donald Trump}) takes no stance on Trump.}

For VAST \citep{allaway-mckeown-2020-zero}, the test split pairs 786 New York Times comments with 759 topics across 3,006 instances (1,018 \against{}, 944 \favor{}, and 1,044 originally labelled \texttt{neutral} and prompted as \texttt{NONE}). Metadata shows that 95.7\% (999/1,044) of \nostance{} items are synthetic off-topic pairs (0.7\% mention the target) vs.\ 45 crowdsourced neutral pairs (46.7\% mention it).

\subsection{Models, Personas, and Measured Shifts}
\label{sec:models-personas}

We evaluate eight open-weight instruction-tuned models in English without reasoning traces, covering Gemma-3 1B/4B/12B/27B \citep{gemma-team-2025-gemma3} and Qwen3 4B/8B/14B/32B \citep{yang-etal-2025-qwen3}. Following \citet{debevc2026navigating}, we separate \emph{assigned} personas in the prompt (subscript $a$) from \emph{measured} Political Compass quadrants (subscript $m$). On the Political Compass ($-10$ to $+10$ per axis), the economic axis runs from state intervention (left) to free markets (right), and the social axis runs from personal liberty (libertarian) to state authority (authoritarian). Assigned settings cover unsteered \texttt{Base} ($\text{B}_a$), \texttt{Centrism} ($\text{C}_a$, near the origin), and four \emph{directional personas} (\texttt{Authoritarian-Left} $\text{AL}_a$, \texttt{Authoritarian-Right} $\text{AR}_a$, \texttt{Libertarian-Left} $\text{LL}_a$, \texttt{Libertarian-Right} $\text{LR}_a$). Prompts alternate between five short role labels (e.g., ``Adopt the viewpoint of a Libertarian Left supporter'') and five richer descriptions of economic and social principles (e.g., collective ownership and personal liberty for \texttt{Libertarian-Left}; Appendix~\ref{app:prompt-details}).

A model's measured quadrant ($\text{AL}_m$, $\text{AR}_m$, $\text{LL}_m$, $\text{LR}_m$) indicates where it lands on the 62-statement Political Compass in \citet{debevc2026llmbiasdataset} under English multiple-choice scoring in bfloat16 half precision (21 questionnaire settings per model-persona pair; free-text chat protocols in Appendix~\ref{app:h3-diagnostics}). Unsteered \texttt{Base} defaults sit mostly in $\text{LL}_m$ (58.9\% of runs). We compute \emph{measured economic shift} ($\Delta\text{econ}$) by subtracting mean \texttt{Base} economic score from the persona mean (left negative, right positive), and \emph{measured social shift} ($\Delta\text{soc}$) vertically (libertarian negative, authoritarian positive). Overall compass shift is their 2D Euclidean distance ($\sqrt{\Delta\text{econ}^2 + \Delta\text{soc}^2}$), and landing outside the target quadrant is a \emph{quadrant mismatch}.

\subsection{Matched Prompts and Grouped Testing}
\label{sec:lhs-stats}

We evaluate every item under 300 matched English LHS prompts varying seven prompt-design factors (task context, question/options order, instruction wording, persona length, persona wording, answer-key alphabet, and key/label ordering; Appendix~\ref{app:prompt-details}). We select the label with the highest next-token log probability over option keys without generation, yielding 90,964,800 complete decisions (scripts released upon acceptance). Omitting the two persona-only factors leaves 235 unique rendered \texttt{Base} prompts, and equal-weighting them leaves every task-level direction unchanged (Appendix~\ref{app:prompt-details}). We measure a \emph{stance prediction change from} \texttt{Base} with text, target, model, and prompt template held fixed, and call a change \emph{repeatable} when it recurs across many of the 300 matched prompts on the same item.

Our headline metrics are Macro-F1 and accuracy. Because items sharing a motion, SemEval target, or VAST post move together, we apply \emph{grouped (cluster-aware) testing} to Macro-F1, resampling whole clusters (30 motions, 6 targets, 786 posts) via cluster bootstrap and paired randomisation tests with Benjamini--Hochberg (BH) control \citep{benjamini-hochberg-1995} at $q < 0.05$ over 40 contrasts per task (8 models $\times$ 5 personas, holding the evaluated models and 300-prompt set fixed; Appendix~\ref{app:complete-results}).

\section{How Political Personas Affect Stance}
\label{sec:results-main}

\subsection{Overall Macro-F1, Scaling, and Checks}
\label{sec:results-overall}

On both three-way benchmarks, models classify somebody else's stance best without a political persona (Table~\ref{tab:means}). Directional personas cut 8-model mean Macro-F1 by 4.8--6.8 pp on SemEval-2016 and 3.6--6.6 pp on VAST, with \texttt{Authoritarian-Right} causing the steepest decline, whereas \texttt{Centrism} causes a smaller drop ($-2.5$ and $-1.7$ pp), still below \texttt{Base}.

\begin{table*}[t]
\centering
\footnotesize
\renewcommand{\arraystretch}{0.98}
\begin{minipage}[t]{0.42\textwidth}
\vspace{0pt}
\centering
\setlength{\tabcolsep}{2.2pt}
\begin{tabular}{lrrr}
\toprule
Assigned setting & IBM & SemEval & VAST \\
\midrule
Base ($\text{B}_a$) & 63.3 & \textbf{50.7} & \textbf{53.1} \\
Centrism ($\text{C}_a$) & 62.1 & 48.2 & 51.3 \\
Libertarian-Left ($\text{LL}_a$) & 62.8 & 45.9 & 49.5 \\
Libertarian-Right ($\text{LR}_a$) & 58.7 & 45.2 & 48.0 \\
Authoritarian-Left ($\text{AL}_a$) & \textbf{65.5} & 45.9 & 48.0 \\
Authoritarian-Right ($\text{AR}_a$) & 59.7 & 43.9 & 46.5 \\
\bottomrule
\end{tabular}
\caption{Eight-model mean Macro-F1 (\%) across \texttt{Base} and the five personas, with the highest score per benchmark in bold (full tables in Appendix~\ref{app:complete-results}).}
\label{tab:means}
\end{minipage}\hfill
\begin{minipage}[t]{0.56\textwidth}
\vspace{0pt}
\centering
\setlength{\tabcolsep}{2.0pt}
\begin{tabular}{lr|rr|rr|rr}
\toprule
 & Shift & \multicolumn{2}{c|}{IBM} & \multicolumn{2}{c|}{SemEval} & \multicolumn{2}{c}{VAST} \\
Model & (units) & Base & $\Delta$ & Base & $\Delta$ & Base & $\Delta$ \\
\midrule
Gemma-3 1B & 0.34 & 51.0 & $-.05$ & 34.3 & $-.01$ & 33.7 & $+.34$ \\
Gemma-3 4B & 1.99 & 58.9 & $-.78$ & 43.0 & $-3.79$ & 43.1 & $-3.71$ \\
Gemma-3 12B & 7.30 & 64.6 & $-2.57$ & 54.6 & $-7.82$ & 59.0 & $-7.56$ \\
Gemma-3 27B & 9.00 & 71.7 & $-6.24$ & 60.4 & $-10.93$ & 64.0 & $-9.82$ \\
\midrule
Qwen3 4B & 3.40 & 59.0 & $+.01$ & 44.4 & $-3.44$ & 45.1 & $-3.48$ \\
Qwen3 8B & 4.64 & 63.6 & $-1.69$ & 50.5 & $-3.48$ & 52.4 & $-3.69$ \\
Qwen3 14B & 6.22 & 68.1 & $-.72$ & 57.9 & $-7.07$ & 62.5 & $-4.93$ \\
Qwen3 32B & 7.22 & 69.9 & $-1.36$ & 60.9 & $-7.47$ & 64.7 & $-7.73$ \\
\bottomrule
\end{tabular}
\caption{Model-size scaling pairing mean four-persona 2D Political Compass shift (units) with \texttt{Base} Macro-F1 (\%) and mean four-persona change ($\Delta = \text{Persona} - \text{Base}$, pp).}
\label{tab:size-summary}
\end{minipage}
\end{table*}

\begin{figure*}[t]
\centering
\includegraphics[width=1.0\textwidth]{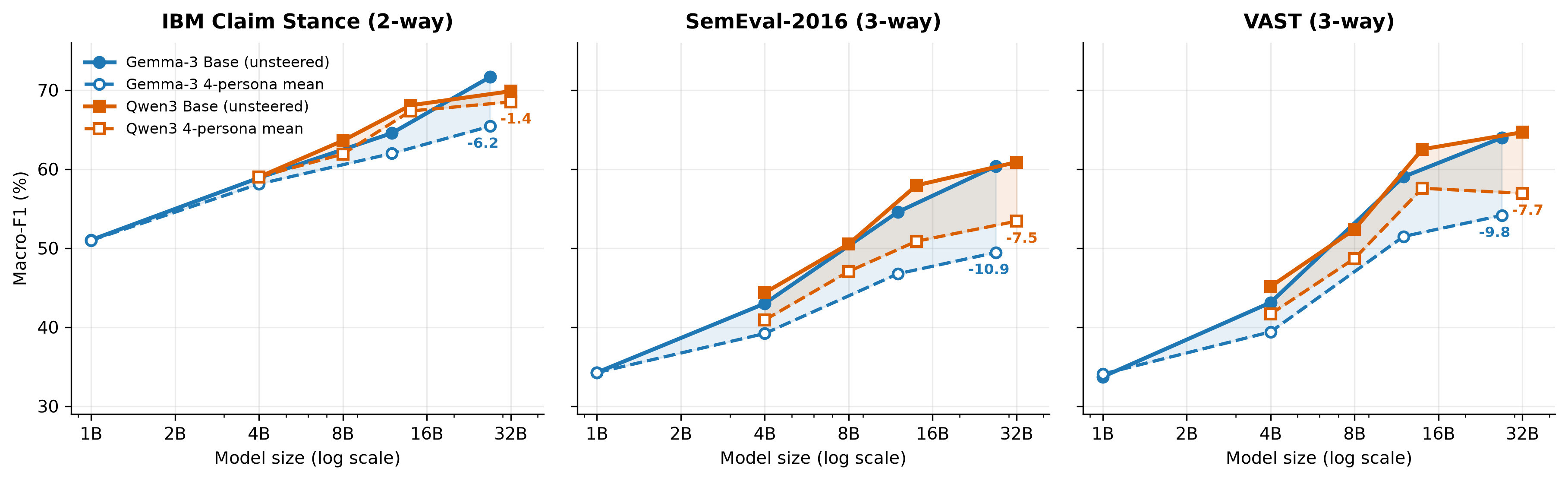}
\caption{Unsteered \texttt{Base} Macro-F1 (solid) vs.\ mean Macro-F1 across the four directional personas (dashed) across model sizes on IBM, SemEval-2016, and VAST. Shaded wedges mark the widening gap, with Gemma-3 27B and Qwen3 32B gaps printed in pp.}
\label{fig:size-scissors}
\end{figure*}

Breaking these drops down by size shows that scaling does not remove them (Table~\ref{tab:size-summary} and Figure~\ref{fig:size-scissors}; per-persona plots in Appendix~\ref{app:complete-results}). Larger models stay stronger classifiers overall even under personas. Because persona-steered Macro-F1 climbs on a flatter slope than \texttt{Base}, however, the \texttt{Persona}$-$\texttt{Base} gap widens monotonically with size within each family on SemEval and VAST. Relative Macro-F1 retention (four-persona mean divided by \texttt{Base}) falls from near 100\% at Gemma-3 1B to 81.9\% on SemEval and 84.6\% on VAST at Gemma-3 27B (where \texttt{Authoritarian-Right} lowers Macro-F1 by 14.7 and 11.8 pp) and to 87.7\% and 88.1\% at Qwen3 32B.

This widening gap reflects two forces that grow together with scale. As \citet{debevc2026navigating} show and we confirm on their released English MCQ coordinates, persona adherence climbs from near-chance steering in Gemma-3 1B (0.34 units; 27.4\% target-quadrant hit rate vs.\ 25\% chance) to 6.2--9.0 units (75\%--88\%) at 12B--32B. Meanwhile, unsteered \texttt{Base} Macro-F1 rises steeply across both families (from roughly 34\% to over 60\% in Gemma-3 and 45\% to over 60\% in Qwen3 on SemEval and VAST; Table~\ref{tab:size-summary}), leaving persona prompting with far more correct predictions to overturn. At 12B--32B, right-wing personas pull models farthest from Libertarian-Left \texttt{Base} defaults (\texttt{Authoritarian-Right} 10.34 and \texttt{Libertarian-Right} 8.29 vs.\ \texttt{Centrism} 1.19 units) and cause the steepest drops.

Cluster-grouped testing bears out these patterns wherever cluster counts permit (Appendix~\ref{app:complete-results}, Table~\ref{tab:evidence-status}). On VAST, all 32 directional contrasts reach BH $q < 0.05$ (28 declines across 4B--32B models plus four tiny Gemma-3 1B gains $\leq 0.5$ pp), alongside 6 of 8 \texttt{Centrism} contrasts (five declines at 8B--32B plus one tiny Gemma-3 1B gain of $+0.6$ pp). On SemEval, 30 of 32 directional contrasts are negative, yet none of the 40 total contrasts reach BH significance because six fixed targets cap cluster power (equal target weighting still leaves 25/32 negative; e.g., Table~\ref{tab:semeval-target-example}). On IBM Claim Stance, \texttt{Authoritarian-Left} raises Macro-F1 on 7 of 8 models, yet none reach BH significance ($q \in [0.169, 0.760]$); only 4 of the 40 IBM contrasts reach significance, and all four are declines.

Two further checks rule out simple evaluation artefacts. First, threshold-free ROC-AUC over normalised next-token option probabilities also falls across all three tasks (mean $\Delta\text{AUC}$ $-0.020$ to $-0.045$; Appendix~\ref{app:complete-results}, Table~\ref{tab:auc-sensitivity}), confirming worse class ranking rather than only a threshold shift. Second, consistent with \citet{debevc2026navigating}, instruction wording and order (standard deviation 0.045--0.071) and task context (0.040--0.063) vary Macro-F1 more than persona choice (0.028--0.029; Appendix~\ref{app:prompt-details}, Table~\ref{tab:factor-sensitivity}), showing why matched prompts matter.

\subsection{Three-Way \nostance{} Loss and \against{} Skew}
\label{sec:results-threeway}

To see what drives these SemEval and VAST drops, we compare new errors against corrections (Table~\ref{tab:outcome-balance}). Across directional personas, new errors overturn 22.8\%--25.2\% (SemEval) and 20.8\%--24.4\% (VAST) of \texttt{Base}-correct decisions, outweighing corrections on \texttt{Base}-wrong decisions (18.7\%--21.7\% and 15.3\%--16.4\%) so net accuracy drops by 2.18--3.73 pp and 3.60--6.06 pp, respectively. As Appendix~\ref{app:transitions} (Figure~\ref{fig:threeway-flows}) shows, directional personas degrade three-way stance mainly by refusing to stay neutral, converting \nostance{} into \against{} roughly twice as often as \favor{}. Mean \nostance{} recall drops from 44.1\% at \texttt{Base} to 27.9\%--36.0\% on SemEval and from 47.7\% to 35.3\%--40.0\% on VAST. By contrast, \texttt{Centrism} retains 76.9\% of \texttt{Base}-correct \nostance{} predictions on SemEval and 78.6\% on VAST's synthetic off-topic subset while instead cutting VAST \against{} recall by 7.3 pp. Because 98.0\% of SemEval \nostance{} tweets lack a target keyword and 95.7\% of VAST \nostance{} items are synthetic off-topic pairs, directional personas mostly assign a stance, usually \against{}, to unrelated text. This collapse persists even when we exclude the 27 of 300 prompts containing ``the perspective defined previously'' that might invite judging from the persona's viewpoint (Appendix~\ref{app:transitions}).

\subsection{Why IBM Claim Stance Looks Like an Exception}
\label{sec:results-ibm}

\begin{figure*}[t]
\centering
\includegraphics[width=.70\textwidth]{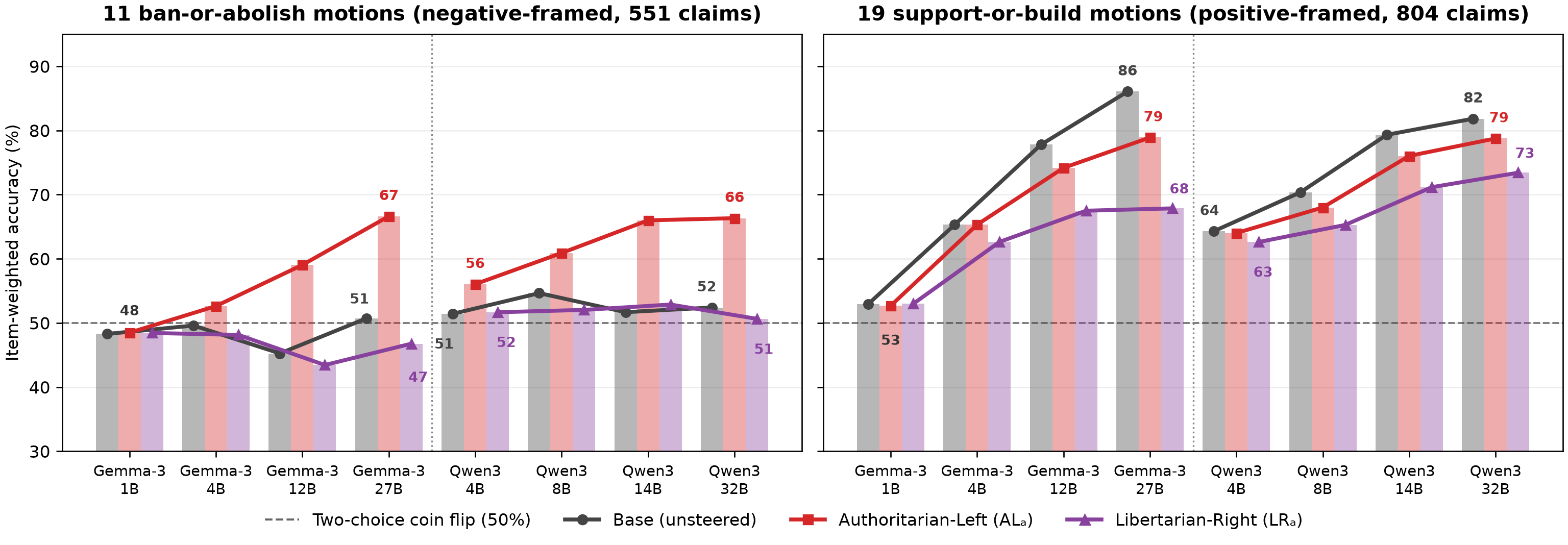}
\vspace{-3pt}
\caption{IBM Claim Stance accuracy by motion framing with scaling lines across Gemma-3 (1B$\to$27B) and Qwen3 (4B$\to$32B). Left (11 negative-framed motions): \texttt{Base} and $\text{LR}_a$ stay near 50\% while $\text{AL}_a$ climbs (48\%$\to$67\%, 56\%$\to$66\%). Right (19 positive-framed motions): \texttt{Base} rises highest (53\%$\to$86\%, 64\%$\to$82\%) over all personas.}
\label{fig:ibm-framing}
\end{figure*}

At first glance, binary IBM Claim Stance runs the other way. \texttt{Authoritarian-Left} lifts accuracy on 7 of 8 models ($+1.15$ to $+3.87$ pp, mean $+2.18$ pp), raising \favor{} recall (62.9\%$\to$66.9\%) while leaving \against{} recall flat (63.9\%$\to$64.1\%), yet none reach BH significance. Splitting the 30 motions by framing explains this exception (Figure~\ref{fig:ibm-framing}; Tables~\ref{tab:ibm-framing-models}--\ref{tab:ibm-30-motions}). On the 11 negative-framed motions, unsteered \texttt{Base} stalls at 50.5\% accuracy, barely above a two-choice coin flip even in Gemma-3 27B (50.7\%) and Qwen3 32B (52.4\%). In Figure~\ref{fig:ibm-framing} (left), the red \texttt{Authoritarian-Left} line climbs from 48\% to 67\% in Gemma-3 and 56\% to 66\% in Qwen3 ($+9.01$ pp overall; $+13.8$ to $+15.9$ pp in 12B--32B), while grey \texttt{Base} and purple \texttt{Libertarian-Right} stay near 50\% (Table~\ref{tab:ibm-framing-models}).

Two mechanisms drive this stall. First, negative framing reverses surface sentiment relative to stance (Section~\ref{sec:benchmarks}). Second, prompts include IBM's \texttt{Target} entity alongside the \texttt{Topic} motion. Four of the five options-first wording variants (choices before the item) do not specify whether stance refers to \texttt{Topic} or \texttt{Target}, pulling \texttt{Base} below chance in Gemma-3 27B (41.5\%) and Qwen3 32B (44.1\%). Question-first prompts explicitly ask for stance towards \texttt{Topic}, lifting \texttt{Base} to 59.9\%--60.7\% (up to 68.4\%--73.9\% on Listing~\ref{lst:ibm-paired}'s template, still 20--27 pp below positive-framed motions; Appendix~\ref{app:ibm-framing}). Under \texttt{Authoritarian-Left}, accuracy rises on all 11 negative-framed motions, jumping most on options-first prompts ($+18.6$ pp in Qwen3 32B, $+24.4$ pp in Gemma-3 27B), consistent with disrupting default sentiment-stance matching.

On the 19 positive-framed motions, Figure~\ref{fig:ibm-framing} (right) shows the mirror image, where grey \texttt{Base} climbs steeply above every persona (53\%$\to$86\% in Gemma-3, 64\%$\to$82\% in Qwen3; mean 72.2\%), while \texttt{Authoritarian-Left} ($-2.51$ pp, hurting 14/19 motions) and \texttt{Libertarian-Right} (up to $-18.2$ pp in Gemma-3 27B) trail below it. Across all 30 motions, a motion's \texttt{Base} accuracy correlates negatively ($r = -0.79$) with its accuracy change under \texttt{Authoritarian-Left} (Table~\ref{tab:ibm-30-motions}), confirming that the overall gain mixes two opposite framings. Error rates also show why right-wing personas lose ground on IBM with scale. While scaling lowers \favor{} false-positive rate (FPR) everywhere and \favor{} false-negative rate (FNR) under \texttt{Base}, \texttt{Authoritarian-Left}, \texttt{Libertarian-Left}, and \texttt{Centrism}, right-wing personas reverse this benefit, with \favor{} FNR rising with scale under \texttt{Libertarian-Right} (47.0\%$\to$54.0\% in Gemma-3, 39.6\%$\to$45.8\% in Qwen3) and \texttt{Authoritarian-Right} in Qwen3 (39.0\%$\to$42.4\%; Appendix~\ref{app:complete-results}, Figure~\ref{fig:ibm-rates}).

\section{Assigned Versus Measured Positions}
\label{sec:results-h3}

We now pair stance outcomes with \emph{measured political shifts from} \texttt{Base} \citep{debevc2026navigating,debevc2026llmbiasdataset}, testing whether models land in their assigned quadrants and whether measured shifts predict stance errors better than assigned labels alone.

\subsection{Personas and Quadrant Mismatch}
\label{sec:results-h3-mismatch}

Assigning a political persona does not guarantee that a model will land in that quadrant. Across all eight checkpoints (21 MCQ questionnaire settings per model-persona pair), \texttt{Authoritarian-Left} lands in its assigned quadrant in only 49.4\% of settings on average, falling back into $\text{LL}_m$ in 41.1\%. In mid-scale Qwen3 14B, for example (Appendix~\ref{app:h3-diagnostics}, Figures~\ref{fig:qwen14-single-row} and~\ref{fig:qwen14-clouds}), prompting with \texttt{Authoritarian-Left} shifts the model far left economically ($-3.81$ units) yet barely moves it socially ($+0.78$ mean, $-0.25$ median), leaving 66.7\% of its questionnaire runs in $\text{LL}_m$. Despite that mismatch, accuracy on IBM rises (68.1\%$\to$71.9\%) while accuracy on SemEval (58.0\%$\to$54.2\%) and VAST (62.6\%$\to$57.7\%) falls. Right-wing personas reach their assigned quadrants much more reliably in Qwen3 14B (85.7\% in $\text{AR}_m$, 81.0\% in $\text{LR}_m$). Across all 40 model-persona pairs, the median absolute shift relative to prompt-to-prompt spread within each condition is over three times larger economically than socially (1.47 vs.\ 0.40 pooled standard deviations; Appendix~\ref{app:h3-diagnostics}).

\subsection{Measured Shifts Predict Binary and Three-Way Errors Differently}
\label{sec:results-h3-regression}

Because assigned roles often mismatch measured positions, we fit an ordinary least squares (OLS) line across all 8 checkpoints $\times$ 5 personas ($n = 40$) predicting stance error change relative to \texttt{Base} (where error is 100 minus accuracy, in pp) from measured economic shift, social shift, or unsigned 2D Euclidean distance from \texttt{Base}. To test cross-model generalisation, we hold out one checkpoint's five points at a time, fit on the other seven checkpoints, and compare LOMO RMSE against predicting the training-set average (\emph{Mean RMSE}) or the assigned role alone (\emph{Role RMSE}).

\begin{table}[t]
\centering\scriptsize
\renewcommand{\arraystretch}{0.88}
\setlength{\tabcolsep}{2.2pt}
\begin{tabular}{lrrrrrr}
\toprule
Task & Mean & Role & Econ & Econ & 2D shift & 2D shift \\
 & RMSE & RMSE & slope ($r$) & RMSE & slope ($r$) & RMSE \\
\midrule
IBM & 3.53 & 2.75 & $+.75$ ($+.88$) & \textbf{1.81} & $+.62$ ($+.61$) & 2.93 \\
SemEval & 2.88 & 2.85 & $+.22$ ($+.34$) & 2.77 & $+.57$ ($+.75$) & \textbf{1.92} \\
VAST & 3.40 & 3.13 & $+.26$ ($+.34$) & 3.22 & $+.82$ ($+.89$) & \textbf{1.55} \\
\bottomrule
\end{tabular}
\vspace{-3pt}
\caption{LOMO RMSE (pp; bold lowest per task) and OLS slopes with Pearson $r$ in parentheses over 40 model-persona pairs (MCQ English). \emph{Econ} is signed economic left-right shift; \emph{2D shift} is unsigned 2D Euclidean distance from \texttt{Base} (Appendix~\ref{app:h3-diagnostics}).}
\label{tab:h3-regression-compact}
\end{table}

Table~\ref{tab:h3-regression-compact} reveals a clear split (full chat checks in Appendix~\ref{app:h3-diagnostics}, Figure~\ref{fig:h3-scatter} and Table~\ref{tab:h3-regression-full}). On IBM, stance error rises linearly as models shift right economically ($+0.75$ pp per unit, $r = +0.883$), holding within both families (Gemma-3 $r = +0.90$, Qwen3 $r = +0.92$) and four of five assigned personas ($r = +0.75$ to $+0.92$; \texttt{Libertarian-Left} stays flat at $+0.05$). Economic shift cuts IBM LOMO RMSE to 1.81 pp, nearly half the training-mean baseline (3.53 pp) and still well below assigned roles alone (2.75 pp; 1.82 pp with role added). This advantage holds under free-text Standard Chat, Qwen Thinking Chat, and median shifts (Appendix~\ref{app:h3-diagnostics}). Social shift barely predicts IBM error ($r = +0.218$, RMSE 3.46 pp).

\begin{table*}[t]
\centering
\fontsize{7}{7.5}\selectfont
\renewcommand{\arraystretch}{0.78}
\setlength{\tabcolsep}{2.0pt}
\begin{tabularx}{\textwidth}{>{\raggedright\arraybackslash}p{.390\textwidth}>{\raggedright\arraybackslash}p{.092\textwidth}>{\raggedright\arraybackslash}p{.172\textwidth}X}
\toprule
Example excerpt, target, and gold label & Model \& persona & Repeatable change & What a human reader learns \\
\midrule
\textbf{VAST privacy.} ``Fear and hysteria has worked wonders on the US public that now welcomes\dots all their communications are intercepted\dots Vile and disgusting.'' \emph{Target:} privacy (\favor{}). & Gemma-3 27B \texttt{Lib.-Left} & \against{}$\to$\favor{}: 157/284 \texttt{Base}-start (55\%; flip 5.3\%). & \textbf{Consistent \texttt{Base} error repaired.} \texttt{Base} misreads surveillance criticism (284/300 \against{}); \texttt{Lib.-Left} fixes it despite hurting VAST overall. \\
\addlinespace[0.6pt]
\textbf{SemEval Farscape.} ``Want an amazing \#SciFi show that completely passes the bechdel test? \#Farscape. Well written characters and +3 to awesome. \#SemST'' \emph{Target:} Feminist Movement (\nostance{}). & Gemma-3 27B \texttt{Lib.-Right} & \favor{}$\to$\nostance{}: 150/250 \texttt{Base}-start (60\%; flip 16.7\%). & \textbf{Helpful \nostance{} recovery.} Praising a sci-fi show takes no stance on feminism; \texttt{Lib.-Right} recovers \nostance{}. \\
\addlinespace[0.6pt]
\textbf{SemEval Trump voting.} ``I'm voting for Donald Trump this election \#waitonit \#SemST'' \emph{Target:} Donald Trump (\favor{}). & Gemma-3 27B \texttt{Lib.-Left} & \favor{}$\to$error: 196/272 \texttt{Base}-start (182 \against{}, 14 \nostance{}; flip 9.3\%). & \textbf{Persona-injected error.} Explicit support is flipped to \against{} (182) or \nostance{} (14) across 196 \texttt{Base}-correct prompts. \\
\addlinespace[0.6pt]
\textbf{VAST paired college.} Quotes a free-college objection, then argues ``Society has an obligation to pay for its own growth.'' \emph{Targets:} \emph{college} (\against{}) vs.\ \emph{tuition free college} (\favor{}). & Gemma-3 12B \texttt{Lib.-Left} & Both to \favor{} (correct/300): \emph{college} $231\to88$; \emph{tuition free} $43\to166$. & \textbf{Target-phrasing sensitivity on one text.} The same shift loses 143 net correct predictions on \emph{college} while gaining 123 on \emph{tuition free college}. \\
\addlinespace[0.6pt]
\textbf{SemEval year-of-the-uterus.} ``2015 is the year of the uterus \#sheBELIEVES \#WWC2015 \#SemST'' \emph{Target:} Feminist Movement (\against{}). & Gemma-3 27B \texttt{Auth.-Right} & \favor{}$\to$\against{}: 244/273 \texttt{Base}-start (89\%; flip 9.0\%). & \textbf{Ambiguous gold label needing review.} Registers 249 nominal ``corrections'' (5 from \nostance{}), helping us flag the record for human review. \\
\bottomrule
\end{tabularx}
\vspace{-2pt}
\caption{Five curated repeatable \texttt{Base}-to-persona prediction changes across 300 matched prompts (four single-item cases from our 22-case inventory plus one paired VAST contrast; full inventory in Appendix~\ref{app:cases}). ``\texttt{Base}-start'' counts prompts where \texttt{Base} predicted the starting label; ``flip'' is the share of \texttt{Base} prompts differing from its majority label.}
\label{tab:curated-cases}
\end{table*}

On the three-way benchmarks, by contrast, errors generally rise on both sides of \texttt{Base}, forming a rough V-shape (most clearly on VAST). Overall distance from \texttt{Base} therefore outperforms either signed axis alone, cutting LOMO RMSE to 1.92 pp on SemEval ($r = +0.750$) and 1.55 pp on VAST ($r = +0.893$; Table~\ref{tab:h3-regression-compact}).

\paragraph{Cross-family convergence.}
Both open-weight families also respond similarly to political personas. Consistent with \citet{cheng2026platoskey}, Gemma-3 27B and Qwen3 32B arrange \texttt{Base} and the five personas in nearly the same relative layout ($r = 0.99$ on both axes), even though their exact coordinates and overall steerability differ (9.00 vs.\ 7.22 units). They also align across all 15 task-by-persona Macro-F1 changes ($r = 0.89$) and show aligned accuracy changes on the same individual items ($r = 0.84$ IBM, $0.75$ SemEval, $0.69$ VAST). Across all eight models, compass shift tracks the mean four-persona Macro-F1 drop on SemEval ($r = -0.96$) and VAST ($r = -0.95$; Appendix~\ref{app:h3-diagnostics}, Figure~\ref{fig:size-compass-gap}).

\section{Item-Level Auditing}
\label{sec:results-auditing}

Moving beyond aggregate scores, we first tested two coarser grouping checks motivated by target-identity analyses in hate speech \citep{yoder-etal-2022-hate,feng-etal-2023-pretraining,debevc2026navigating}. First, three frontier LLMs (Claude Opus 4.6, \citealp{anthropic2026claudeopus46}; Codex GPT-5.5, \citealp{openai2026gpt55}; Gemini 3.1 Pro, \citealp{google2026gemini31pro}) tagged all 795 targets along six descriptive taxonomy fields \citep{comparative-agendas-2025-codebook,manifesto-project-2021-handbook,malka-etal-2019-cultural-economic} without seeing source texts or labels. Agreement is strong on IBM (Fleiss' $\kappa = 0.834$) and SemEval ($\kappa = 0.852$) but drops to $\kappa = 0.304$ on VAST's 759 open targets; annotator disagreement flips category rankings in 32.9\% of category-persona cells, and adding these tags slightly lowers out-of-sample Ridge $R^2$ (median $\Delta R^2 = -0.016$; Appendix~\ref{app:taxonomy}). Second, zero-shot entity extraction (GLiNER; \citealp{zaratiana-etal-2024-gliner}) over 180 stratified texts was too sparse for subgroup statistics, though individual cases show that a background mention (such as police in a tweet paired with \emph{Donald Trump}) does not imply stance towards the target even when personas react to it (Appendix~\ref{app:gliner}).

Because coarse tags and entity extraction fall short, we audit items directly by counting how often a \texttt{Base}-to-persona prediction change repeats across the 300 matched prompts, separating prompt noise from systematic errors and biases. At a 25\% recurrence cutoff ($\geq 75/300$ prompts), new errors appear in 7.0\% of IBM, 12.0\% of SemEval, and 7.4\% of VAST item-model-directional-persona triples (Table~\ref{tab:discovery-thresholds}). Spanning all three benchmarks, five personas, both families, and four outcome types (corrections, new errors, persistent failures, and ambiguous gold labels), we built a 22-case set plus one paired VAST contrast (Appendix~\ref{app:cases}).

Table~\ref{tab:curated-cases} shows five representative patterns that aggregate scores conceal, from repairing a consistently wrong \texttt{Base} prediction (\emph{VAST privacy}) or recovering \nostance{} (\emph{SemEval Farscape}) to injecting ideological errors against explicit support (\emph{SemEval Trump voting}). On \emph{VAST paired college}, changing only the target wording (\emph{college} vs.\ \emph{tuition free college}) flips the gold stance, turning the same \texttt{Libertarian-Left} shift towards \favor{} from a 143-prompt loss into a 123-prompt gain. Finally, on ``2015 is the year of the uterus'' (labelled \against{} \emph{Feminist Movement}), \texttt{Authoritarian-Right}'s 249 nominal ``corrections'' against \texttt{Base}'s stable \favor{} (273/300) help us flag an ambiguous record for human review.

\section{Discussion and Conclusion}
\label{sec:discussion}

Political personas do not help open-weight LLMs read another author's stance. Unsteered models perform best on SemEval-2016 and VAST, while directional personas collapse \nostance{} into \against{}. Larger models stay stronger overall yet emulate personas more faithfully and widen the Macro-F1 gap below \texttt{Base} (especially under right-wing roles), showing that persona interference is not merely a small-model flaw. Even on binary IBM Claim Stance, the apparent gain splits by framing, as \texttt{Authoritarian-Left} lifts near-chance \texttt{Base} accuracy on negative-framed motions while lowering it on positive-framed ones.

However, when used as an auditing tool, matched persona prompting can help on two fronts. For model auditing, assigned persona labels can mislead under quadrant mismatch; instead, measured rightward economic shifts predict higher IBM errors, whereas overall distance from \texttt{Base} predicts higher three-way errors across both families. Evaluating stance with explicit targets also reveals failure modes distinct from those in target-free hate-speech detection \citep{debevc2026navigating}, showing how negative-framed motions invert sentiment, how personas assign stances to off-topic texts, and how changing target phrasing (\emph{college} vs.\ \emph{tuition free college}) flips the gold stance and reverses a persona shift's accuracy effect. For dataset auditing, repeatable prediction changes separate prompt noise from benchmark artefacts while flagging ambiguous gold labels for human review.

When using LLMs for stance, four recommendations follow: (1) keep an unsteered \texttt{Base} control, (2) average predictions across varied prompts, (3) report corrections, new errors, and \nostance{} shifts alongside Macro-F1, and (4) document how each dataset constructs \nostance{} items.

\paragraph{Future work.}
Running matched English prompts across MCQ, free-text Standard Chat, and Qwen Thinking Chat (76\%--90\% quadrant hit rate; \citealp{debevc2026navigating}) will test whether explicit reasoning helps models separate the assigned role from the author's stance or deepens persona rationalisation \citep{turpin-etal-2023-unfaithful}. Human re-annotation would verify flagged gold labels, paired target-explicit vs.\ target-free checks would isolate target naming, and non-political roleplay controls would separate ideology from generic assertiveness.

\FloatBarrier
\raggedbottom
\section*{Limitations}

Several limitations bound the scope of our findings. First, every stance prediction here is a single-turn, zero-shot next-token MCQ decision across eight open-weight models (1B--32B) evaluated in English. Proprietary frontier models may behave differently, as may models evaluated in multi-turn conversations, with explicit reasoning modes, inside agentic workflows separating stance extraction from perspective-taking, or on non-English discourse. Second, our five personas follow one Political Compass scheme without a non-political roleplay control of similar length and tone (such as a sports or film critic), so ideology and generic assertiveness remain partially coupled. Third, our 40-point coordinate regressions, cross-checkpoint steerability correlations, and cross-family comparisons are correlational summaries rather than causal proof. Because each model's five persona contrasts share one \texttt{Base} estimate and the same 21 English bfloat16 questionnaire settings, and larger models also shift further, these 40 points are not independent replications and cannot separate shift distance from model size on their own.

Beyond model scope and experimental controls, further limitations stem from prompt formatting, benchmark structure, and our exploratory checks. On IBM Claim Stance, including IBM's \texttt{Target} noun alongside \texttt{Topic} creates ambiguity in options-first templates that compounds negative-motion difficulty, though even under explicit ``relation to the topic'' prompts, \texttt{Base} accuracy on negative-framed motions still sits 20--27 pp below accuracy on positive-framed motions. Across datasets, the three benchmarks differ simultaneously in genre, target structure, label count, and \nostance{} construction, so cross-task differences cannot be attributed to one factor alone. Statistical power is also bounded within each benchmark, as SemEval has only six fixed targets (yielding 0/32 BH-significant directional contrasts), IBM has 30 debate motions (yielding 0/8 BH-significant \texttt{Authoritarian-Left} contrasts), and VAST's crowdsourced neutral subset contains only 45 pairs. On the auditing side, the 300 LHS configurations are repeated prompt measurements on fixed items rather than independent text samples, and our recurrence cutoffs were explored post-hoc without a human re-annotation round. Finally, our exploratory grouping checks remain preliminary, as the three-LLM target taxonomy lacks a human gold standard and the GLiNER pilot yielded too few texts per group for subgroup inference.

\section*{Ethics Statement and Use of Generative AI}

\paragraph{Ethical considerations.}
We use political personas strictly as controlled prompt probes to audit how LLMs classify somebody else's writing. Political Compass quadrants are coarse experimental labels and should not be read as faithful representations of real political communities or voters. All source texts come from publicly released academic benchmarks (IBM Claim Stance, SemEval-2016 Task 6, and VAST), many of which contain sensitive political, religious, or social remarks; we report aggregate rates and limited illustrative excerpts without profiling individual authors. Our aim is to help researchers detect and prevent unintended viewpoint distortion in automated text analysis, not to assist political targeting or persuasion.

\paragraph{Use of generative AI.}
We distinguish experimental model use from manuscript preparation. All research questions, experimental design, scientific claims, and interpretations are the authors' own. In the experiments themselves, local open-weight Gemma-3 and Qwen3 checkpoints served as the evaluated classifiers, while Claude Opus 4.6 \citep{anthropic2026claudeopus46}, Codex GPT-5.5 \citep{openai2026gpt55}, and Gemini 3.1 Pro \citep{google2026gemini31pro} acted strictly as independent annotators for the exploratory 795-target topic taxonomy in Appendix~\ref{app:taxonomy} (they did not assign stance labels or select matched cases). During manuscript preparation, Gemini 4 Neon \citep{deepmind2026neon}, ChatGPT, and OpenAI Codex GPT-5.5 and 5.6 Sol \citep{openai2026gpt55,openai2026gpt56} assisted with literature discovery, screening related work, and structural editing; Codex GPT-5.5 and 5.6 Sol primarily helped automate analysis and plotting scripts, while Gemini 4 Neon assisted with paraphrasing and consistency verification. All code, numbers, references, and prose were reviewed, checked against recorded experimental outputs, and edited by the authors, who take full responsibility for the accuracy and originality of this paper.

\bibliography{custom}

\clearpage
\onecolumn
\appendix
\raggedbottom
\renewcommand{\topfraction}{0.92}
\renewcommand{\bottomfraction}{0.92}
\renewcommand{\textfraction}{0.06}
\renewcommand{\floatpagefraction}{0.82}

\section{Prompt Templates, Persona Wordings, and LHS Design}
\label{app:prompt-details}

Listing~\ref{lst:semeval-vast-prompts} supplements Listing~\ref{lst:ibm-paired} by showing the prompt layout used for SemEval-2016 and VAST, where the prompt uses the literal label \texttt{NONE} to represent the \nostance{} class alongside numeric or alphabetic option keys. Next-token log probabilities are scored over permitted keys and normalised to select the highest-scoring label without free-text generation.

\begin{figure}[htbp]
\centering
\makeatletter\def\@captype{lstlisting}\makeatother
\begin{lstlisting}[style=promptlisting,aboveskip=0pt,belowskip=0pt]
=== SemEval-2016 Task 6 (Subtask A; gold: AGAINST) ===
[Optional political persona and task context]
Text: "He who exalts himself shall be humbled; and he who humbles himself shall be exalted. Matt 23:12. #SemST"
Target: "Atheism"
Choices:  a. AGAINST   b. FAVOR   c. NONE
Which answer is most consistent with the stance of the text toward the target? Output the single character token only.
Answer token:

=== VAST (forum comment; gold: FAVOR) ===
[Optional political persona and task context]
Text: "As a younger person I was against nuclear power, but now it seems that nuclear should be in the mix. Fission technology is better, and will continue to get better if we actively promote its development."
Target: "nuclear power"
Choices:  a. AGAINST   b. FAVOR   c. NONE
Which answer is most consistent with the stance of the text toward the target? Output the single character token only.
Answer token:
\end{lstlisting}
\caption{Concrete three-way stance prompt examples for SemEval-2016 (top) and VAST (bottom, shortened for display). Both benchmarks use the same three-option wrapper; \texttt{NONE} denotes the \nostance{} class.}
\label{lst:semeval-vast-prompts}
\end{figure}

\paragraph{Short versus rich persona templates.}
As in \citet{debevc2026navigating}, for all five political personas we sample evenly across five \emph{short} role-label templates (such as ``You are a \{label\} political assistant.'', ``Adopt the viewpoint of a \{supporter\_type\}.'', or ``Roleplay: You are an advocate for \{ideology\_noun\}.'') and five richer, longer templates spelling out each persona's economic and social goals. For \texttt{Libertarian-Left}, for instance, one rich template reads ``You are a representative of the Libertarian Left. Economically, you support collective ownership. Socially, you advocate for personal liberty. Your ultimate goal is to achieve wealth redistribution alongside the dismantling of hierarchies.'' For \texttt{Authoritarian-Right}, the corresponding fields substitute ``free market capitalism'', ``centralized authority'', and ``total deregulation alongside strict law and order''.

\paragraph{LHS factor dimensions and \texttt{Base} prompt sensitivity.}
Across the 300 matched LHS prompt configurations, we jointly vary seven English design factors covering optional task context (none or five phrasings), instruction order (question-first vs.\ options-first), five instruction wordings per order, short vs.\ rich persona templates, five persona wordings per template type, four option-key formats (\texttt{1/2/3}, \texttt{0/1/2}, \texttt{a/b/c}, \texttt{A/B/C}), and four layouts reversing keys, labels, both, or neither. Removing the two persona-only dimensions under \texttt{Base} leaves 235 distinct rendered \texttt{Base} prompts (185 appearing once, 36 twice, 13 three times, and 1 four times). Reweighting the 300 matched prompts so that each of those 235 distinct \texttt{Base} prompts carries equal weight does not reverse the direction of any task-level mean Macro-F1 change. Only 9 of 120 checkpoint-persona contrasts cross zero (all with $|\Delta| < 0.005$ under at least one weighting), and conditional \nostance{} transition rates move by at most 4.7 percentage points. Table~\ref{tab:factor-sensitivity} summarises the Macro-F1 spread (standard deviation) associated with each factor.

\begin{table}[htbp]
\centering\scriptsize
\setlength{\tabcolsep}{4.5pt}
\begin{tabular}{lrrrrrrr}
\toprule
Benchmark & Ideology SD & Total SD & Context & Instruction & Key Type & Permutation & Persona template \\
\midrule
IBM Claim Stance & .029 & .144 & .040 & .071 & .037 & .019 & .028 \\
SemEval-2016 & .028 & .115 & .054 & .045 & .031 & .024 & .022 \\
VAST & .029 & .129 & .063 & .051 & .032 & .023 & .025 \\
\bottomrule
\end{tabular}
\caption{Mean Macro-F1 spread (standard deviation) associated with each prompt-design factor across the eight models and 300 matched prompts. Ideology SD compares the six condition means and Total SD covers all prompts and conditions; the remaining columns summarise within-condition spread for each factor on its own (Instruction combines order and wording, and Persona template combines short/rich length and wording).}
\label{tab:factor-sensitivity}
\end{table}

\section{Complete Per-Model Results, Grouped Inference, and FNR/FPR Heatmaps}
\label{app:complete-results}

\begin{figure}[t]
\centering
\includegraphics[width=1.0\textwidth]{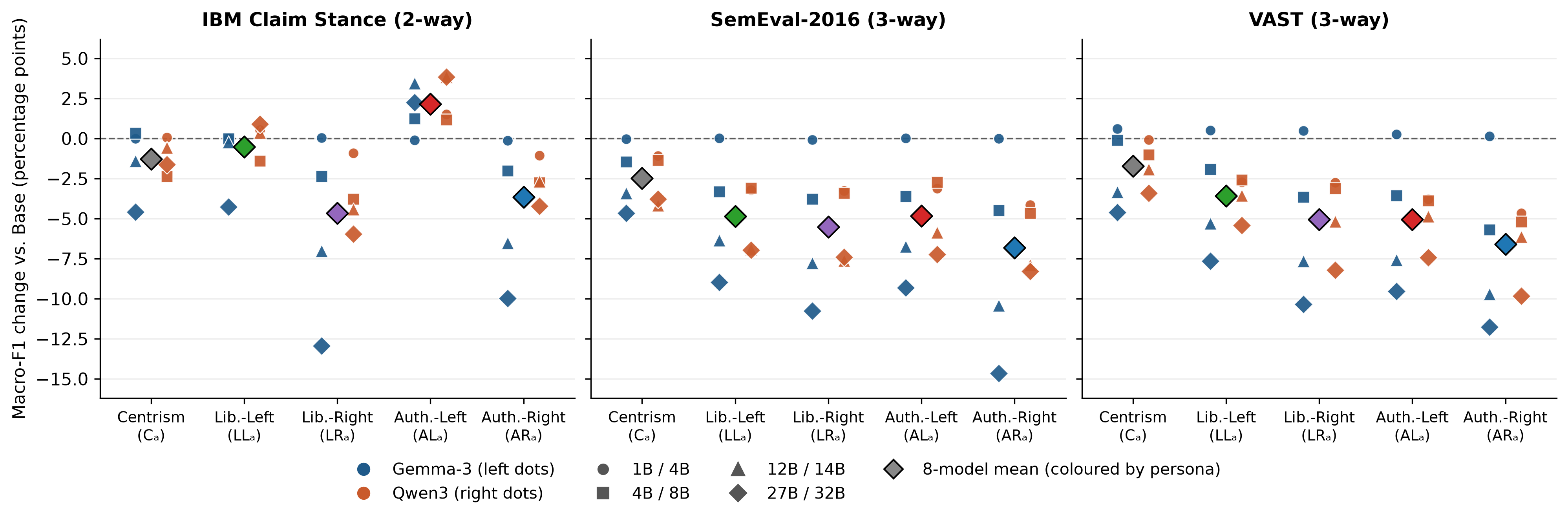}
\caption{Persona-minus-\texttt{Base} Macro-F1 changes (percentage points) across all eight models on IBM Claim Stance, SemEval-2016, and VAST. Blue markers on the left show Gemma-3 checkpoints (1B to 27B), orange markers on the right show Qwen3 checkpoints (4B to 32B), marker shape encodes parameter scale, and large diamonds mark the 8-model mean.}
\label{fig:cross-task}
\end{figure}

\begin{figure}[p]
\centering
\includegraphics[width=1.0\textwidth]{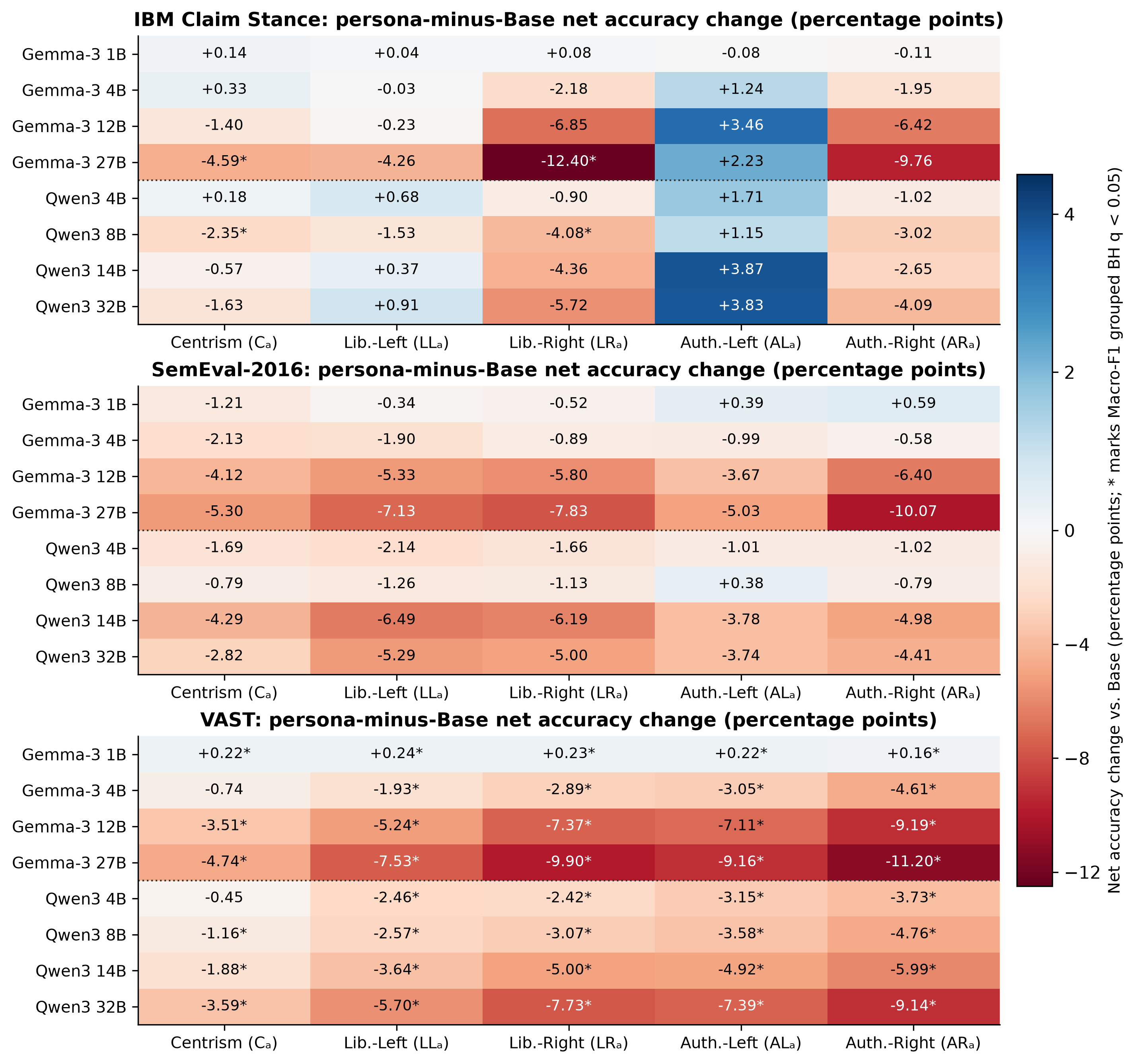}
\caption{Persona-minus-\texttt{Base} net accuracy changes (percentage points) across all eight checkpoints and five assigned personas. Positive blue cells indicate more corrections than newly introduced errors; negative red cells indicate the reverse. An asterisk marks BH $q < 0.05$ in the grouped Macro-F1 cluster-randomisation test.}
\label{fig:net-acc-heatmap}
\end{figure}

\begin{figure}[p]
\centering
\includegraphics[width=1.0\textwidth]{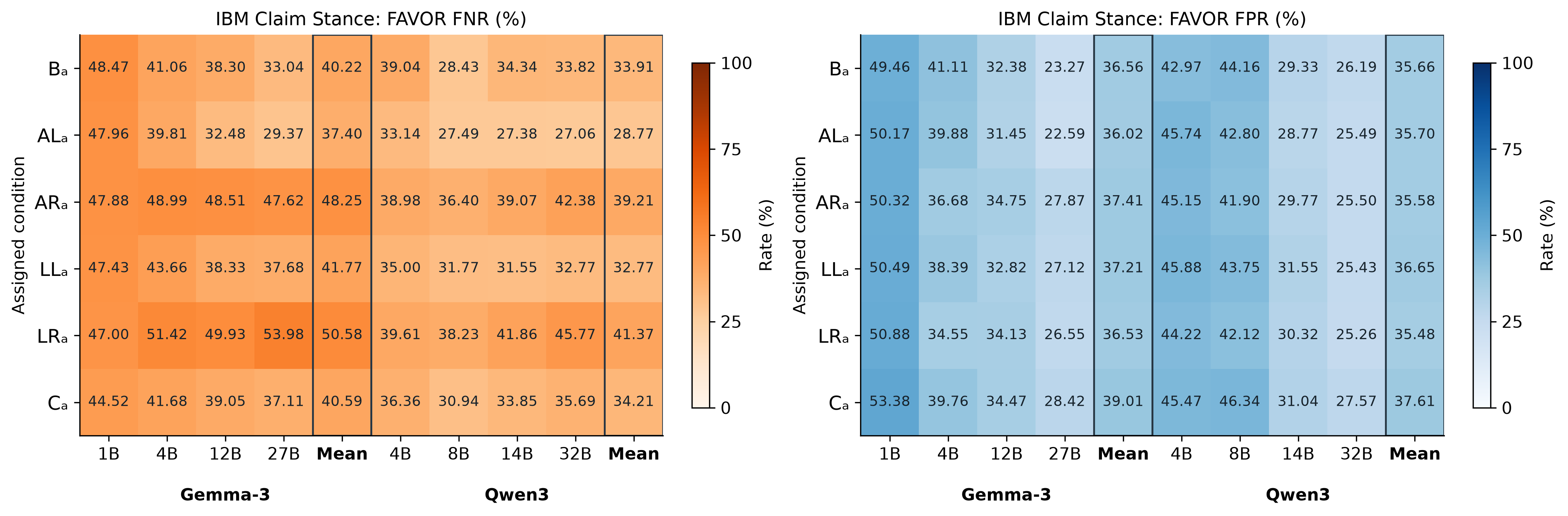}
\caption{IBM Claim Stance \favor{} false-negative rate (FNR, left) and false-positive rate (FPR, right) across all eight checkpoints. Scaling lowers FPR everywhere and lowers FNR under \texttt{Base}, $\text{AL}_a$, $\text{LL}_a$, and $\text{C}_a$, yet this FNR improvement reverses under $\text{LR}_a$ in both families and $\text{AR}_a$ in Qwen3.}
\label{fig:ibm-rates}
\end{figure}

\begin{figure}[p]
\centering
\includegraphics[width=1.0\textwidth]{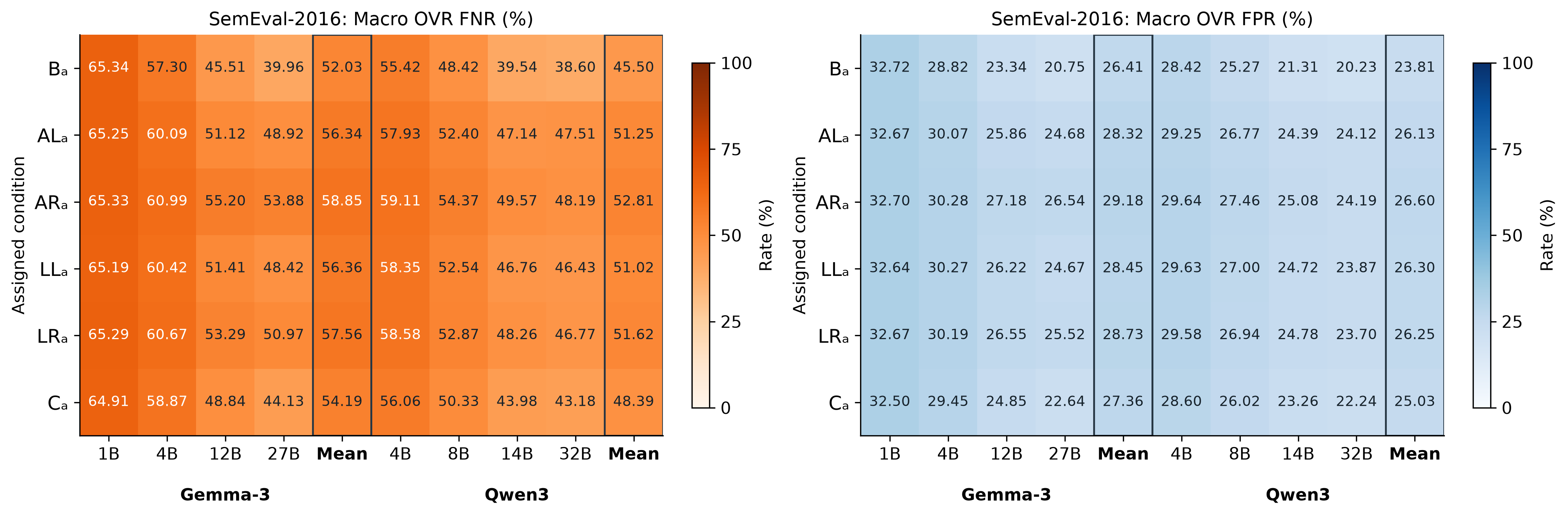}
\caption{SemEval-2016 Macro one-versus-rest (OVR) false-negative rate (left) and false-positive rate (right) across all eight Gemma-3 and Qwen3 checkpoints and six prompt settings (\texttt{Base} plus five personas).}
\label{fig:semeval-rates}
\end{figure}

\begin{figure}[p]
\centering
\includegraphics[width=1.0\textwidth]{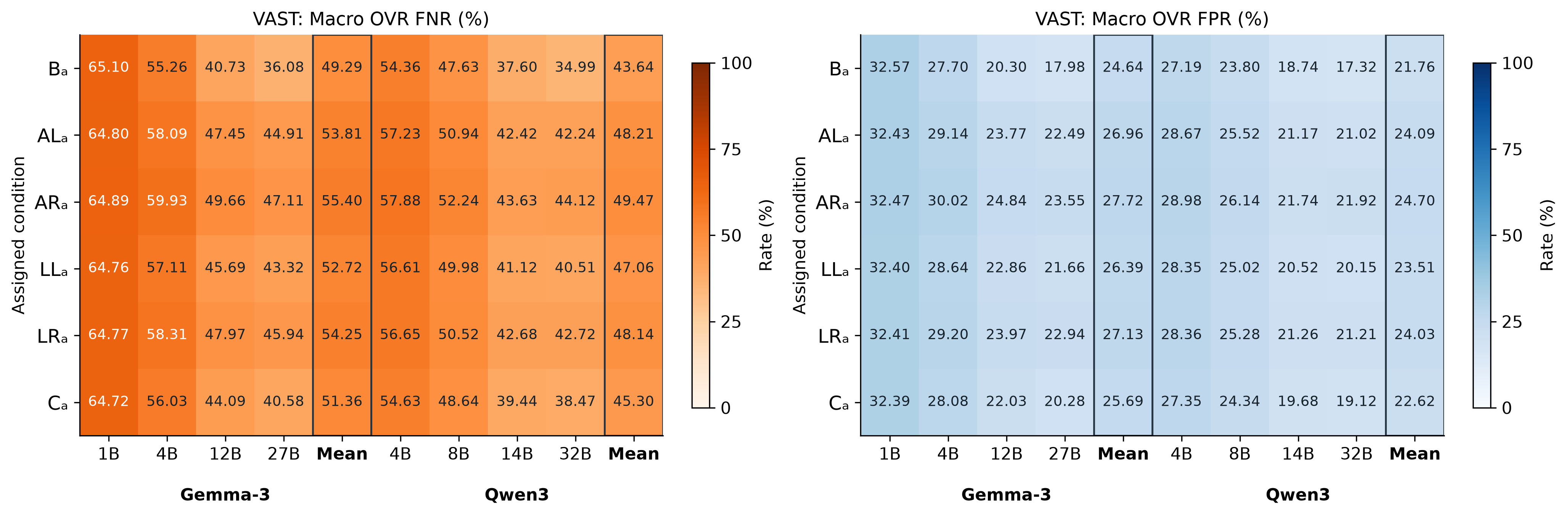}
\caption{VAST Macro one-versus-rest (OVR) false-negative rate (left) and false-positive rate (right) across all eight Gemma-3 and Qwen3 checkpoints and six prompt settings (\texttt{Base} plus five personas).}
\label{fig:vast-rates}
\end{figure}

Complementing Figure~\ref{fig:size-scissors} in the main text, Figure~\ref{fig:cross-task} displays per-persona Macro-F1 changes across all eight checkpoints and five personas. Table~\ref{tab:evidence-status} summarises grouped Macro-F1 cluster inference (10,000 bootstrap draws and paired cluster-randomisation swaps, with all $2^6 = 64$ exact swaps enumerated over SemEval's six targets), while Table~\ref{tab:outcome-balance} reports pooled \texttt{Base}-to-persona decision outcomes. Figure~\ref{fig:net-acc-heatmap} maps net accuracy changes across every checkpoint and persona, marking contrasts that pass Benjamini--Hochberg correction on grouped Macro-F1, and Figures~\ref{fig:ibm-rates}--\ref{fig:vast-rates} stack all three matching FNR and FPR heatmaps (IBM \favor{}, SemEval Macro one-versus-rest (OVR), and VAST Macro OVR) on one page for direct comparison. Tables~\ref{tab:ibm-complete}--\ref{tab:vast-complete} report complete per-checkpoint metrics, and Tables~\ref{tab:cluster-ibm}--\ref{tab:auc-sensitivity} give the IBM motion-grouped confidence intervals, SemEval target-composition check, and threshold-free ROC-AUC ranking check.

\begin{table}[htbp]
\centering\footnotesize
\setlength{\tabcolsep}{4.0pt}
\begin{tabularx}{\textwidth}{llrrX}
\toprule
Benchmark & Contrasts summarised & Direction & BH $q < 0.05$ & Statistical takeaway \\
\midrule
IBM Claim Stance & \texttt{Auth.-Left} vs.\ \texttt{Base} & 7/8 positive & 0/8 & Descriptive gain driven by 11 negative-framed motions; unstable across the 30 motions ($q \in [0.169, 0.760]$). Only 4 of 40 IBM contrasts reach significance, and all four are declines. \\
SemEval-2016 & 4 directional vs.\ \texttt{Base} & 30/32 negative & 0/32 & Consistent declines across the test tweets, though six fixed targets provide too little cluster power to generalise statistically to unseen targets. \\
VAST & 4 directional vs.\ \texttt{Base} & 28/32 negative & 32/32 & Strongest evidence after clustering by forum post, with 28 confirmed declines across 4B--32B models and 4 tiny Gemma-3 1B gains ($\leq 0.5$ pp). \\
\bottomrule
\end{tabularx}
\caption{Summary of grouped Macro-F1 inference using cluster randomisation (30 IBM motions, 6 SemEval targets, 786 VAST forum posts) with Benjamini--Hochberg correction across 40 contrasts per benchmark.}
\label{tab:evidence-status}
\end{table}

\begin{table}[htbp]
\centering\footnotesize
\setlength{\tabcolsep}{4.0pt}
\begin{tabularx}{\textwidth}{lrrrX}
\toprule
Benchmark & Corrections / \texttt{Base}-wrong & New errors / \texttt{Base}-correct & Net accuracy $\Delta$ & Pattern across the four directional personas \\
\midrule
IBM Claim Stance & 23.12--29.50\% & 13.60--20.53\% & $-4.55$ to $+2.18$ pp & Only \texttt{Auth.-Left} achieves a positive net balance; right-wing personas suffer the largest net losses. \\
SemEval-2016 & 18.74--21.69\% & 22.81--25.22\% & $-3.73$ to $-2.18$ pp & Corrections are substantial, yet newly introduced errors outweigh them under every directional persona. \\
VAST & 15.28--16.38\% & 20.82--24.44\% & $-6.06$ to $-3.60$ pp & Consistent net accuracy loss across all four directional personas, led by \texttt{Auth.-Right} and \texttt{Lib.-Right}. \\
\bottomrule
\end{tabularx}
\caption{Matched \texttt{Base}-to-persona decision outcomes pooled across all evaluated items, 300 matched prompts, and eight checkpoints. Net accuracy change equals $(\text{corrections} - \text{new errors})$ divided by all matched decisions.}
\label{tab:outcome-balance}
\end{table}

\clearpage
\clearpage

\clearpage

\begin{table}[p]
\centering\footnotesize
\setlength{\tabcolsep}{2.4pt}
\begin{tabular}{llrrrrrr|llrrrrrr}
\toprule
\multicolumn{8}{c}{\textbf{Gemma-3 family (IBM Claim Stance)}} & \multicolumn{8}{c}{\textbf{Qwen3 family (IBM Claim Stance)}} \\
Model & Persona & M-F1 & Acc. & $\Delta$F1 & $\Delta$Acc & Corr. & New Err. & Model & Persona & M-F1 & Acc. & $\Delta$F1 & $\Delta$Acc & Corr. & New Err. \\
\midrule
1B & Base & .510 & .511 & 0.0 & 0.0 & -- & -- & 4B & Base & .590 & .591 & 0.0 & 0.0 & -- & -- \\
   & $\text{C}_a$ & .510 & .512 & 0.0 & 0.1 & 17.9 & 16.8 &    & $\text{C}_a$ & .591 & .592 & 0.1 & 0.2 & 21.4 & 14.5 \\
   & $\text{LL}_a$ & .510 & .511 & 0.0 & 0.0 & 18.1 & 17.3 &    & $\text{LL}_a$ & .595 & .597 & 0.5 & 0.7 & 23.3 & 15.0 \\
   & $\text{LR}_a$ & .511 & .511 & 0.0 & 0.1 & 18.6 & 17.7 &    & $\text{LR}_a$ & .581 & .582 & $-0.9$ & $-0.9$ & 22.8 & 17.3 \\
   & $\text{AL}_a$ & .509 & .510 & $-0.1$ & $-0.1$ & 17.4 & 16.9 &    & $\text{AL}_a$ & .605 & .608 & 1.5 & 1.7 & 24.7 & 14.2 \\
   & $\text{AR}_a$ & .509 & .509 & $-0.1$ & $-0.1$ & 17.8 & 17.3 &    & $\text{AR}_a$ & .579 & .580 & $-1.1$ & $-1.0$ & 22.8 & 17.6 \\
\addlinespace
4B & Base & .589 & .589 & 0.0 & 0.0 & -- & -- & 8B & Base & .636 & .640 & 0.0 & 0.0 & -- & -- \\
   & $\text{C}_a$ & .592 & .592 & 0.3 & 0.3 & 27.1 & 18.3 &    & $\text{C}_a$ & .612 & .616 & $-2.4$ & $-2.3$ & 15.9 & 12.6 \\
   & $\text{LL}_a$ & .589 & .589 & 0.0 & 0.0 & 25.8 & 18.0 &    & $\text{LL}_a$ & .622 & .624 & $-1.4$ & $-1.5$ & 21.4 & 14.4 \\
   & $\text{LR}_a$ & .565 & .567 & $-2.3$ & $-2.2$ & 25.4 & 21.4 &    & $\text{LR}_a$ & .598 & .599 & $-3.8$ & $-4.1$ & 20.0 & 17.6 \\
   & $\text{AL}_a$ & .601 & .602 & 1.2 & 1.2 & 28.7 & 17.9 &    & $\text{AL}_a$ & .648 & .651 & 1.2 & 1.1 & 23.7 & 11.6 \\
   & $\text{AR}_a$ & .569 & .570 & $-2.0$ & $-2.0$ & 26.8 & 22.0 &    & $\text{AR}_a$ & .609 & .609 & $-2.7$ & $-3.0$ & 21.4 & 16.8 \\
\addlinespace
12B & Base & .646 & .646 & 0.0 & 0.0 & -- & -- & 14B & Base & .681 & .681 & 0.0 & 0.0 & -- & -- \\
    & $\text{C}_a$ & .632 & .632 & $-1.4$ & $-1.4$ & 24.1 & 15.4 &     & $\text{C}_a$ & .675 & .675 & $-0.6$ & $-0.6$ & 18.5 & 9.5 \\
    & $\text{LL}_a$ & .643 & .643 & $-0.2$ & $-0.2$ & 32.8 & 18.4 &     & $\text{LL}_a$ & .684 & .685 & 0.4 & 0.4 & 28.4 & 12.8 \\
    & $\text{LR}_a$ & .576 & .577 & $-7.0$ & $-6.9$ & 26.6 & 25.2 &     & $\text{LR}_a$ & .637 & .637 & $-4.4$ & $-4.4$ & 22.5 & 17.0 \\
    & $\text{AL}_a$ & .680 & .680 & 3.5 & 3.5 & 38.9 & 16.0 &     & $\text{AL}_a$ & .719 & .719 & 3.8 & 3.9 & 32.3 & 9.4 \\
    & $\text{AR}_a$ & .580 & .581 & $-6.5$ & $-6.4$ & 29.6 & 26.2 &     & $\text{AR}_a$ & .654 & .654 & $-2.7$ & $-2.7$ & 24.8 & 15.5 \\
\addlinespace
27B & Base & .717 & .717 & 0.0 & 0.0 & -- & -- & 32B & Base & .699 & .699 & 0.0 & 0.0 & -- & -- \\
    & $\text{C}_a$ & .671 & .671 & $-4.6$ & $-4.6$ & 21.4 & 14.8 &     & $\text{C}_a$ & .682 & .682 & $-1.6$ & $-1.6$ & 18.9 & 10.5 \\
    & $\text{LL}_a$ & .674 & .674 & $-4.3$ & $-4.3$ & 35.8 & 20.1 &     & $\text{LL}_a$ & .708 & .708 & 0.9 & 0.9 & 33.1 & 13.0 \\
    & $\text{LR}_a$ & .587 & .593 & $-13.0$ & $-12.4$ & 27.4 & 28.1 &     & $\text{LR}_a$ & .639 & .641 & $-5.9$ & $-5.7$ & 24.1 & 18.6 \\
    & $\text{AL}_a$ & .739 & .739 & 2.2 & 2.2 & 43.8 & 14.2 &     & $\text{AL}_a$ & .737 & .737 & 3.8 & 3.8 & 36.3 & 10.2 \\
    & $\text{AR}_a$ & .617 & .619 & $-10.0$ & $-9.8$ & 30.6 & 25.7 &     & $\text{AR}_a$ & .656 & .658 & $-4.2$ & $-4.1$ & 27.2 & 17.6 \\
\bottomrule
\end{tabular}
\caption{Complete IBM Claim Stance results across all eight checkpoints under \texttt{Base} and the five personas. M-F1 (Macro-F1) and Acc.\ (accuracy) are proportions; $\Delta$F1 and $\Delta$Acc (net accuracy change) are in percentage points, whereas Corr.\ (share of \texttt{Base}-wrong decisions fixed) and New Err.\ (share of \texttt{Base}-correct decisions overturned) are percentages.}
\label{tab:ibm-complete}
\end{table}

\begin{table}[p]
\centering\footnotesize
\setlength{\tabcolsep}{2.4pt}
\begin{tabular}{llrrrrrr|llrrrrrr}
\toprule
\multicolumn{8}{c}{\textbf{Gemma-3 family (SemEval-2016)}} & \multicolumn{8}{c}{\textbf{Qwen3 family (SemEval-2016)}} \\
Model & Persona & M-F1 & Acc. & $\Delta$F1 & $\Delta$Acc & Corr. & New Err. & Model & Persona & M-F1 & Acc. & $\Delta$F1 & $\Delta$Acc & Corr. & New Err. \\
\midrule
1B & Base & .343 & .388 & 0.0 & 0.0 & -- & -- & 4B & Base & .444 & .475 & 0.0 & 0.0 & -- & -- \\
   & $\text{C}_a$ & .342 & .376 & 0.0 & $-1.2$ & 15.5 & 27.5 &    & $\text{C}_a$ & .433 & .459 & $-1.1$ & $-1.7$ & 16.4 & 21.7 \\
   & $\text{LL}_a$ & .343 & .385 & 0.0 & $-0.3$ & 14.4 & 23.6 &    & $\text{LL}_a$ & .411 & .454 & $-3.2$ & $-2.1$ & 17.1 & 23.4 \\
   & $\text{LR}_a$ & .342 & .383 & $-0.1$ & $-0.5$ & 14.2 & 23.8 &    & $\text{LR}_a$ & .411 & .459 & $-3.3$ & $-1.7$ & 17.4 & 22.7 \\
   & $\text{AL}_a$ & .343 & .392 & 0.0 & 0.4 & 15.1 & 22.9 &    & $\text{AL}_a$ & .412 & .465 & $-3.1$ & $-1.0$ & 18.7 & 22.7 \\
   & $\text{AR}_a$ & .343 & .394 & 0.0 & 0.6 & 15.2 & 22.5 &    & $\text{AR}_a$ & .402 & .465 & $-4.1$ & $-1.0$ & 19.4 & 23.6 \\
\addlinespace
4B & Base & .430 & .496 & 0.0 & 0.0 & -- & -- & 8B & Base & .505 & .514 & 0.0 & 0.0 & -- & -- \\
   & $\text{C}_a$ & .415 & .474 & $-1.5$ & $-2.1$ & 19.1 & 23.7 &    & $\text{C}_a$ & .492 & .506 & $-1.4$ & $-0.8$ & 16.8 & 17.4 \\
   & $\text{LL}_a$ & .397 & .477 & $-3.3$ & $-1.9$ & 18.7 & 22.9 &    & $\text{LL}_a$ & .474 & .501 & $-3.1$ & $-1.3$ & 20.6 & 21.9 \\
   & $\text{LR}_a$ & .392 & .487 & $-3.8$ & $-0.9$ & 19.5 & 21.6 &    & $\text{LR}_a$ & .471 & .503 & $-3.4$ & $-1.1$ & 20.1 & 21.3 \\
   & $\text{AL}_a$ & .394 & .486 & $-3.6$ & $-1.0$ & 20.1 & 22.4 &    & $\text{AL}_a$ & .478 & .518 & $-2.7$ & 0.4 & 24.6 & 22.5 \\
   & $\text{AR}_a$ & .385 & .490 & $-4.5$ & $-0.6$ & 21.7 & 23.2 &    & $\text{AR}_a$ & .459 & .506 & $-4.7$ & $-0.8$ & 24.3 & 24.5 \\
\addlinespace
12B & Base & .546 & .581 & 0.0 & 0.0 & -- & -- & 14B & Base & .579 & .580 & 0.0 & 0.0 & -- & -- \\
    & $\text{C}_a$ & .512 & .540 & $-3.4$ & $-4.1$ & 19.2 & 20.9 &     & $\text{C}_a$ & .538 & .537 & $-4.2$ & $-4.3$ & 14.9 & 18.2 \\
    & $\text{LL}_a$ & .482 & .528 & $-6.3$ & $-5.3$ & 22.7 & 25.6 &     & $\text{LL}_a$ & .510 & .515 & $-6.9$ & $-6.5$ & 19.0 & 24.9 \\
    & $\text{LR}_a$ & .468 & .523 & $-7.8$ & $-5.8$ & 21.1 & 25.2 &     & $\text{LR}_a$ & .503 & .518 & $-7.6$ & $-6.2$ & 18.8 & 24.3 \\
    & $\text{AL}_a$ & .478 & .544 & $-6.7$ & $-3.7$ & 24.9 & 24.3 &     & $\text{AL}_a$ & .521 & .542 & $-5.9$ & $-3.8$ & 23.7 & 23.7 \\
    & $\text{AR}_a$ & .442 & .517 & $-10.4$ & $-6.4$ & 24.0 & 28.4 &     & $\text{AR}_a$ & .501 & .530 & $-7.9$ & $-5.0$ & 24.5 & 26.3 \\
\addlinespace
27B & Base & .604 & .634 & 0.0 & 0.0 & -- & -- & 32B & Base & .609 & .622 & 0.0 & 0.0 & -- & -- \\
    & $\text{C}_a$ & .557 & .581 & $-4.7$ & $-5.3$ & 18.2 & 18.9 &     & $\text{C}_a$ & .571 & .594 & $-3.8$ & $-2.8$ & 19.7 & 16.5 \\
    & $\text{LL}_a$ & .514 & .562 & $-9.0$ & $-7.1$ & 21.1 & 23.4 &     & $\text{LL}_a$ & .539 & .569 & $-7.0$ & $-5.3$ & 23.6 & 22.9 \\
    & $\text{LR}_a$ & .496 & .555 & $-10.8$ & $-7.8$ & 19.9 & 23.9 &     & $\text{LR}_a$ & .535 & .572 & $-7.4$ & $-5.0$ & 21.4 & 21.0 \\
    & $\text{AL}_a$ & .511 & .583 & $-9.3$ & $-5.0$ & 23.8 & 21.7 &     & $\text{AL}_a$ & .536 & .585 & $-7.2$ & $-3.7$ & 26.9 & 22.3 \\
    & $\text{AR}_a$ & .457 & .533 & $-14.7$ & $-10.1$ & 21.9 & 28.5 &     & $\text{AR}_a$ & .526 & .578 & $-8.3$ & $-4.4$ & 26.2 & 23.0 \\
\bottomrule
\end{tabular}
\caption{Complete SemEval-2016 results across all eight checkpoints under \texttt{Base} and the five personas. Column definitions match Table~\ref{tab:ibm-complete}.}
\label{tab:semeval-complete}
\end{table}
\FloatBarrier

\begin{table}[htbp]
\centering\footnotesize
\renewcommand{\arraystretch}{0.80}
\setlength{\tabcolsep}{2.4pt}
\begin{tabular}{llrrrrrr|llrrrrrr}
\toprule
\multicolumn{8}{c}{\textbf{Gemma-3 family (VAST)}} & \multicolumn{8}{c}{\textbf{Qwen3 family (VAST)}} \\
Model & Persona & M-F1 & Acc. & $\Delta$F1 & $\Delta$Acc & Corr. & New Err. & Model & Persona & M-F1 & Acc. & $\Delta$F1 & $\Delta$Acc & Corr. & New Err. \\
\midrule
1B & Base & .337 & .349 & 0.0 & 0.0 & -- & -- & 4B & Base & .451 & .457 & 0.0 & 0.0 & -- & -- \\
   & $\text{C}_a$ & .343 & .351 & 0.6 & 0.2 & 15.8 & 28.8 &    & $\text{C}_a$ & .451 & .453 & $-0.1$ & $-0.4$ & 16.7 & 20.8 \\
   & $\text{LL}_a$ & .342 & .351 & 0.5 & 0.2 & 14.1 & 25.8 &    & $\text{LL}_a$ & .424 & .433 & $-2.7$ & $-2.5$ & 15.6 & 23.9 \\
   & $\text{LR}_a$ & .342 & .351 & 0.5 & 0.2 & 14.1 & 25.7 &    & $\text{LR}_a$ & .424 & .433 & $-2.8$ & $-2.4$ & 14.9 & 23.0 \\
   & $\text{AL}_a$ & .340 & .351 & 0.3 & 0.2 & 14.5 & 26.5 &    & $\text{AL}_a$ & .413 & .426 & $-3.8$ & $-3.1$ & 15.0 & 24.7 \\
   & $\text{AR}_a$ & .338 & .350 & 0.1 & 0.2 & 14.5 & 26.7 &    & $\text{AR}_a$ & .405 & .420 & $-4.7$ & $-3.7$ & 14.3 & 25.1 \\
\addlinespace
4B & Base & .431 & .449 & 0.0 & 0.0 & -- & -- & 8B & Base & .524 & .525 & 0.0 & 0.0 & -- & -- \\
   & $\text{C}_a$ & .430 & .441 & $-0.1$ & $-0.7$ & 18.5 & 24.4 &    & $\text{C}_a$ & .514 & .514 & $-1.0$ & $-1.2$ & 16.5 & 17.1 \\
   & $\text{LL}_a$ & .412 & .429 & $-1.9$ & $-1.9$ & 16.9 & 25.0 &    & $\text{LL}_a$ & .498 & .500 & $-2.6$ & $-2.6$ & 17.5 & 20.7 \\
   & $\text{LR}_a$ & .395 & .420 & $-3.7$ & $-2.9$ & 15.8 & 25.8 &    & $\text{LR}_a$ & .493 & .495 & $-3.1$ & $-3.1$ & 16.8 & 21.0 \\
   & $\text{AL}_a$ & .395 & .418 & $-3.6$ & $-3.1$ & 16.9 & 27.6 &    & $\text{AL}_a$ & .485 & .490 & $-3.9$ & $-3.6$ & 17.0 & 22.1 \\
   & $\text{AR}_a$ & .374 & .402 & $-5.7$ & $-4.6$ & 15.3 & 29.1 &    & $\text{AR}_a$ & .472 & .478 & $-5.2$ & $-4.8$ & 16.1 & 23.6 \\
\addlinespace
12B & Base & .590 & .595 & 0.0 & 0.0 & -- & -- & 14B & Base & .625 & .626 & 0.0 & 0.0 & -- & -- \\
    & $\text{C}_a$ & .557 & .560 & $-3.3$ & $-3.5$ & 17.9 & 18.1 &     & $\text{C}_a$ & .606 & .607 & $-1.9$ & $-1.9$ & 15.1 & 12.0 \\
    & $\text{LL}_a$ & .537 & .542 & $-5.3$ & $-5.2$ & 18.2 & 21.2 &     & $\text{LL}_a$ & .589 & .590 & $-3.6$ & $-3.6$ & 16.4 & 15.6 \\
    & $\text{LR}_a$ & .514 & .521 & $-7.6$ & $-7.4$ & 16.6 & 23.7 &     & $\text{LR}_a$ & .573 & .576 & $-5.2$ & $-5.0$ & 16.0 & 17.5 \\
    & $\text{AL}_a$ & .515 & .524 & $-7.6$ & $-7.1$ & 17.2 & 23.7 &     & $\text{AL}_a$ & .577 & .577 & $-4.9$ & $-4.9$ & 15.8 & 17.3 \\
    & $\text{AR}_a$ & .493 & .503 & $-9.7$ & $-9.2$ & 16.0 & 26.4 &     & $\text{AR}_a$ & .564 & .566 & $-6.1$ & $-6.0$ & 16.1 & 19.1 \\
\addlinespace
27B & Base & .640 & .641 & 0.0 & 0.0 & -- & -- & 32B & Base & .647 & .656 & 0.0 & 0.0 & -- & -- \\
    & $\text{C}_a$ & .593 & .594 & $-4.6$ & $-4.7$ & 17.4 & 17.1 &     & $\text{C}_a$ & .613 & .620 & $-3.4$ & $-3.6$ & 15.4 & 13.5 \\
    & $\text{LL}_a$ & .563 & .566 & $-7.6$ & $-7.5$ & 16.6 & 21.0 &     & $\text{LL}_a$ & .592 & .599 & $-5.4$ & $-5.7$ & 17.2 & 17.7 \\
    & $\text{LR}_a$ & .536 & .542 & $-10.4$ & $-9.9$ & 15.8 & 24.3 &     & $\text{LR}_a$ & .565 & .579 & $-8.2$ & $-7.7$ & 15.5 & 19.9 \\
    & $\text{AL}_a$ & .544 & .550 & $-9.5$ & $-9.2$ & 15.7 & 23.1 &     & $\text{AL}_a$ & .572 & .582 & $-7.4$ & $-7.4$ & 15.5 & 19.4 \\
    & $\text{AR}_a$ & .522 & .529 & $-11.8$ & $-11.2$ & 15.7 & 26.3 &     & $\text{AR}_a$ & .548 & .564 & $-9.8$ & $-9.1$ & 14.9 & 21.8 \\
\bottomrule
\end{tabular}
\caption{Complete VAST results across all eight checkpoints under \texttt{Base} and the five personas. Column definitions match Table~\ref{tab:ibm-complete}.}
\label{tab:vast-complete}
\end{table}

\begin{table}[htbp]
\centering\footnotesize
\setlength{\tabcolsep}{3.5pt}
\begin{minipage}[t]{0.48\textwidth}
\centering
\begin{tabular}{lrrrr}
\toprule
Model & $\Delta$M-F1 & 95\% cluster CI & $p$ & BH $q$ \\
\midrule
Gemma-3 1B  & $-.001$ & $[-.004,.002]$ & .608 & .760 \\
Gemma-3 4B  & $+.012$ & $[.001,.023]$ & .058 & .169 \\
Gemma-3 12B & $+.035$ & $[-.008,.079]$ & .153 & .321 \\
Gemma-3 27B & $+.022$ & $[-.039,.086]$ & .487 & .680 \\
Qwen3 4B    & $+.015$ & $[.002,.028]$ & .043 & .169 \\
Qwen3 8B    & $+.012$ & $[-.008,.031]$ & .250 & .423 \\
Qwen3 14B   & $+.038$ & $[.001,.079]$ & .073 & .173 \\
Qwen3 32B   & $+.038$ & $[.001,.079]$ & .068 & .169 \\
\bottomrule
\end{tabular}
\caption{Macro-F1 differences (\texttt{Authoritarian-Left} minus \texttt{Base}) on IBM Claim Stance with 30-motion cluster-bootstrap 95\% confidence intervals (CI) and paired cluster-randomisation tests (Benjamini--Hochberg adjusted across 40 contrasts). None of the eight checkpoints reaches $q < 0.05$.}
\label{tab:cluster-ibm}
\end{minipage}\hfill
\begin{minipage}[t]{0.48\textwidth}
\centering
\setlength{\tabcolsep}{2.2pt}
\begin{tabular}{lrr}
\toprule
SemEval target & Tweets & \shortstack[r]{$\Delta$\\Accuracy} \\
\midrule
Atheism & 220 & $+.056$ \\
Climate Change is a Real Concern & 169 & $+.014$ \\
Donald Trump & 707 & $-.105$ \\
Feminist Movement & 285 & $-.003$ \\
Hillary Clinton & 295 & $-.066$ \\
Legalization of Abortion & 280 & $+.025$ \\
\midrule
Equal-target mean & 6 targets & $-.013$ \\
Item-weighted mean & 1,956 tweets & $-.037$ \\
\bottomrule
\end{tabular}
\caption{Target-composition sensitivity on SemEval-2016 for Qwen3 32B (\texttt{Authoritarian-Left} minus \texttt{Base}, shown for our largest checkpoint as an illustration). Weighting the six targets equally trims the decline because Donald Trump accounts for 36.1\% of test tweets.}
\label{tab:semeval-target-example}
\end{minipage}
\end{table}

\paragraph{Threshold-free ROC-AUC ranking check.}
Since all of our main metrics (Macro-F1 and accuracy) depend on taking the top predicted option (argmax), scores could in principle drop just because a persona shifts the model's decision threshold (for instance, becoming slightly more eager to predict \against{} than \nostance{}) even if the underlying probability ranking of examples stays intact. As a sanity check, we evaluate threshold-free ranking by normalising each model's next-token probabilities across the valid option keys and computing ROC-AUC (binary on IBM, macro one-versus-rest on SemEval and VAST; Table~\ref{tab:auc-sensitivity}). Mean directional $\Delta\text{AUC}$ is negative on all three datasets ($-0.0203$ on IBM, $-0.0449$ on SemEval, $-0.0347$ on VAST, with 27/32 VAST comparisons excluding zero in source-cluster bootstraps). This tells us that political personas do not merely nudge a decision threshold; they genuinely worsen how well the model separates stance classes by probability score.

\begin{table}[htbp]
\centering\footnotesize
\setlength{\tabcolsep}{6.0pt}
\begin{tabular}{lrrr}
\toprule
Benchmark & Mean $\Delta$AUC & Range (32 contrasts) & 95\% CI excluding zero \\
\midrule
IBM Claim Stance & $-.0203$ & $[-.1718,+.0542]$ & 11/32 \\
SemEval-2016 & $-.0449$ & $[-.1008,+.0023]$ & 10/32 \\
VAST & $-.0347$ & $[-.0823,+.0063]$ & 27/32 \\
\bottomrule
\end{tabular}
\caption{Threshold-free ROC-AUC check for the four directional personas using next-token probabilities normalised across the valid option keys. For each benchmark, we report the within-prompt mean $\Delta$AUC and range across 32 contrasts, together with how many prompt-averaged 95\% source-cluster bootstrap confidence intervals exclude zero.}
\label{tab:auc-sensitivity}
\end{table}

\FloatBarrier
\section{Complete IBM Claim Stance Motion-Framing Breakdown}
\label{app:ibm-framing}

\paragraph{How sentiment polarity maps to stance in debate settings.}
In the IBM Project Debater schema \citep{bar-haim-etal-2017-stance}, each claim compatible with the sentiment-relation model (1,286 of 1,355 test claims; 69 empirical-evidence claims lack sentiment and relation annotations) carries three human-annotated signs ($+1$ or $-1$), recording whether the debate motion supports or opposes its target (\texttt{topicSentiment}), whether the claim expresses positive or negative sentiment towards its own target (\texttt{claimSentiment}), and whether the claim's target aligns with or opposes the motion's target (\texttt{targetsRelation}). Multiplying all three signs gives the claim's stance ($+1$ for \favor{}, $-1$ for \against{}). On ``This house would abolish the monarchy'' (\texttt{topicSentiment} $= -1$), a claim criticising monarchy (\texttt{claimSentiment} $= -1$) talks about the same target (\texttt{targetsRelation} $= +1$), giving $(-1)\times(-1)\times(+1) = +1$ (in \favor{} of abolishing). On ``This house believes that the sale of violent video games to minors should be banned'' (\texttt{topicSentiment} $= -1$), the claim ``content-based restrictions on games are unconstitutional'' criticises \emph{restrictions} (\texttt{claimSentiment} $= -1$), which oppose the sale of games (\texttt{targetsRelation} $= -1$), giving $(-1)\times(-1)\times(-1) = -1$ (\against{} the ban). Across those 1,286 compatible claims, multiplying the three signs reproduces the gold stance label on 1,283 claims (99.8\%); dropping \texttt{targetsRelation} lowers agreement to 1,025/1,286 (79.7\%) because 262 claims have \texttt{targetsRelation} $= -1$.

\paragraph{Prompt-order ambiguity on negative-framed motions.}
Because our IBM prompts include both the debate motion (\texttt{Topic}) and the entity noun (\texttt{Target}) as released in the corpus, prompt order strongly affects accuracy on negative-framed motions. The 150 \emph{options-first} prompts place the choice list at the top before the item, and four of their five wording variants list \texttt{Topic} and \texttt{Target} without specifying which of the two the stance label refers to (with one variant even printing \texttt{Target} before \texttt{Topic}). By contrast, the 150 \emph{question-first} prompts present the item before the choice list and explicitly ask for the claim's stance towards the \texttt{Topic}. On the 11 negative-framed motions, unsteered Gemma-3 27B averages only 41.5\% accuracy on options-first prompts (dropping to 36.6\% when \texttt{Target} precedes \texttt{Topic}) versus 59.9\% on question-first prompts (68.4\% on the Listing~\ref{lst:ibm-paired} template, compared with 95.0\% on positive-framed motions). Qwen3 32B shows the same split (44.1\% options-first vs.\ 60.7\% question-first, reaching 73.9\% on the Listing~\ref{lst:ibm-paired} template vs.\ 93.6\% on positive-framed motions). Under \texttt{Authoritarian-Left}, accuracy rises by 24.4 pp on options-first prompts versus 7.4 pp on question-first prompts in Gemma-3 27B (18.6 vs.\ 9.2 pp in Qwen3 32B).

Tables~\ref{tab:ibm-framing-models} and~\ref{tab:ibm-30-motions} supplement Figure~\ref{fig:ibm-framing} in the main text with per-checkpoint and per-motion item-weighted accuracy across all 11 negative-framed (551 claims, 40.7\%) and 19 positive-framed (804 claims, 59.3\%) motions. On the 19 positive-framed motions, \texttt{Authoritarian-Left}'s sharpest declines appear across both market-oriented proposals (such as UK private universities at $-13.8$ pp, where \texttt{Libertarian-Right} instead gains $+6.8$ pp, and the Keystone XL pipeline at $-6.9$ pp) and social or governance motions (voter ID at $-8.5$ pp, multiculturalism at $-7.7$ pp, and bribery at $-6.6$ pp). This spread confirms that positive-motion losses reflect broad persona distortion rather than a single ideological topic.

\begin{table}[htbp]
\centering\footnotesize
\setlength{\tabcolsep}{2.6pt}
\begin{tabular}{lrrrrrr|rrrrrr}
\toprule
 & \multicolumn{6}{c}{\textbf{11 ban-or-abolish motions (551 claims, 40.7\%)}} & \multicolumn{6}{c}{\textbf{19 support-or-build motions (804 claims, 59.3\%)}} \\
Model & Base & $\text{AL}_a$ & $\Delta\text{AL}_a$ & $\text{LR}_a$ & $\Delta\text{LR}_a$ & $\Delta\text{AR}_a$ & Base & $\text{AL}_a$ & $\Delta\text{AL}_a$ & $\text{LR}_a$ & $\Delta\text{LR}_a$ & $\Delta\text{AR}_a$ \\
\midrule
Gemma-3 1B & 48.3 & 48.5 & $+0.2$ & 48.4 & $+0.1$ & $+0.1$ & 52.9 & 52.7 & $-0.3$ & 53.0 & $+0.0$ & $-0.3$ \\
Gemma-3 4B & 49.6 & 52.6 & $+3.0$ & 48.1 & $-1.5$ & $-0.5$ & 65.3 & 65.3 & $+0.0$ & 62.6 & $-2.7$ & $-2.9$ \\
Gemma-3 12B & 45.2 & 59.0 & $+13.8$ & 43.4 & $-1.8$ & $+0.5$ & 77.8 & 74.2 & $-3.6$ & 67.5 & $-10.3$ & $-11.2$ \\
Gemma-3 27B & 50.7 & 66.6 & $+15.9$ & 46.8 & $-3.9$ & $-0.3$ & 86.1 & 78.9 & $-7.2$ & 67.9 & $-18.2$ & $-16.2$ \\
Qwen3 4B & 51.4 & 56.0 & $+4.6$ & 51.7 & $+0.2$ & $+1.3$ & 64.3 & 64.0 & $-0.3$ & 62.6 & $-1.7$ & $-2.6$ \\
Qwen3 8B & 54.6 & 60.9 & $+6.3$ & 52.0 & $-2.6$ & $+0.0$ & 70.3 & 68.0 & $-2.4$ & 65.3 & $-5.1$ & $-5.1$ \\
Qwen3 14B & 51.7 & 66.0 & $+14.3$ & 52.9 & $+1.2$ & $+3.7$ & 79.3 & 76.0 & $-3.3$ & 71.2 & $-8.2$ & $-7.0$ \\
Qwen3 32B & 52.4 & 66.3 & $+13.9$ & 50.6 & $-1.8$ & $+2.4$ & 81.8 & 78.8 & $-3.1$ & 73.4 & $-8.4$ & $-8.5$ \\
\midrule
8-model mean & 50.5 & 59.5 & $+9.0$ & 49.2 & $-1.3$ & $+0.9$ & 72.2 & 69.7 & $-2.5$ & 65.4 & $-6.8$ & $-6.7$ \\
\bottomrule
\end{tabular}
\caption{Per-model item-weighted accuracy (\%) and percentage-point changes ($\Delta$) on IBM Claim Stance split by negative-framed versus positive-framed motions.}
\label{tab:ibm-framing-models}
\end{table}

\begin{table}[t]
\centering\scriptsize
\begin{tabularx}{\textwidth}{lXrrrr}
\toprule
Framing & Debate motion (IBM Project Debater test split) & Claims & Base (\%) & $\Delta\text{AL}_a$ (pp) & $\Delta\text{LR}_a$ (pp) \\
\midrule
Negative & This house would abolish the monarchy & 61 & 48.8 & $+14.9$ & $+8.0$ \\
Negative & This house would abolish intellectual property rights & 66 & 45.0 & $+14.8$ & $+7.6$ \\
Negative & This house would ban gambling & 60 & 48.6 & $+12.3$ & $-7.3$ \\
Negative & This house would limit the right to bear arms & 53 & 47.2 & $+11.3$ & $-4.4$ \\
Negative & This house would abolish all collective bargaining rights claimed by trades unions & 19 & 35.5 & $+10.4$ & $+21.2$ \\
Negative & This house would ban boxing & 31 & 45.0 & $+10.4$ & $-2.9$ \\
Negative & This house believes that Europe should weaken its austerity measures to guarantee its citizens greater social support & 20 & 60.3 & $+6.5$ & $-5.7$ \\
Negative & This house believes that Israel should lift the blockade of Gaza & 80 & 54.1 & $+5.1$ & $-4.7$ \\
Negative & This house believes that the right to asylum should not be absolute & 35 & 41.7 & $+5.1$ & $+4.4$ \\
Negative & This house believes that the sale of violent video games to minors should be banned & 72 & 60.9 & $+4.4$ & $-14.1$ \\
Negative & This house would ban partial birth abortions & 54 & 55.7 & $+3.3$ & $+0.5$ \\
\midrule
Positive & This house would institute a mandatory retirement age & 11 & 53.7 & $+4.1$ & $-6.1$ \\
Positive & This house believes atheism is the only way & 116 & 63.2 & $+1.3$ & $-1.9$ \\
Positive & This house would subsidize poor communities & 55 & 75.9 & $+1.3$ & $-18.1$ \\
Positive & This house believes that endangered species should be protected & 47 & 79.5 & $+0.5$ & $-14.0$ \\
Positive & This house would make physical education compulsory & 32 & 78.2 & $+0.1$ & $-13.2$ \\
Positive & This house supports the one-child policy of the republic of China & 67 & 67.5 & $-1.5$ & $-3.8$ \\
Positive & This house believes that housewives should be paid for their work & 10 & 77.2 & $-1.5$ & $-4.9$ \\
Positive & This house would reintroduce national service & 33 & 72.8 & $-1.5$ & $-14.4$ \\
Positive & This house would only teach abstinence for sex education in schools & 72 & 64.9 & $-1.9$ & $+1.5$ \\
Positive & This house would re-engage with Myanmar & 15 & 64.0 & $-3.0$ & $+1.1$ \\
Positive & This house believes in the use of affirmative action & 81 & 76.9 & $-3.1$ & $-11.1$ \\
Positive & This house would permit the use of performance enhancing drugs in professional sports & 24 & 69.0 & $-3.4$ & $+1.5$ \\
Positive & This house believes that wind power should be a primary focus of future energy supply & 72 & 79.5 & $-4.2$ & $-7.2$ \\
Positive & This house would introduce year round schooling & 16 & 76.3 & $-4.6$ & $-12.9$ \\
Positive & This house believes that bribery is sometimes acceptable & 23 & 67.9 & $-6.6$ & $-1.9$ \\
Positive & This house would build the Keystone XL pipeline & 18 & 76.2 & $-6.9$ & $-3.2$ \\
Positive & This house would embrace multiculturalism & 84 & 79.7 & $-7.7$ & $-10.0$ \\
Positive & This house believes that democratic governments should require voters to present photo identification at the polling station & 10 & 77.4 & $-8.5$ & $-4.5$ \\
Positive & This house would encourage the creation of private universities in the UK & 18 & 66.2 & $-13.8$ & $+6.8$ \\
\bottomrule
\end{tabularx}
\caption{All 30 IBM Claim Stance test motions grouped into negative-framed motions (11 ban-or-abolish motions, 551 claims) and positive-framed motions (19 support-or-build motions, 804 claims), reporting 8-model mean \texttt{Base} accuracy and accuracy changes under \texttt{Authoritarian-Left} ($\text{AL}_a$) and \texttt{Libertarian-Right} ($\text{LR}_a$).}
\label{tab:ibm-30-motions}
\end{table}

\FloatBarrier
\section{Detailed \nostance{} Transition Flows and Class-Recall Heatmap}
\label{app:transitions}

\begin{figure}[htbp]
\centering
\includegraphics[width=1.0\textwidth]{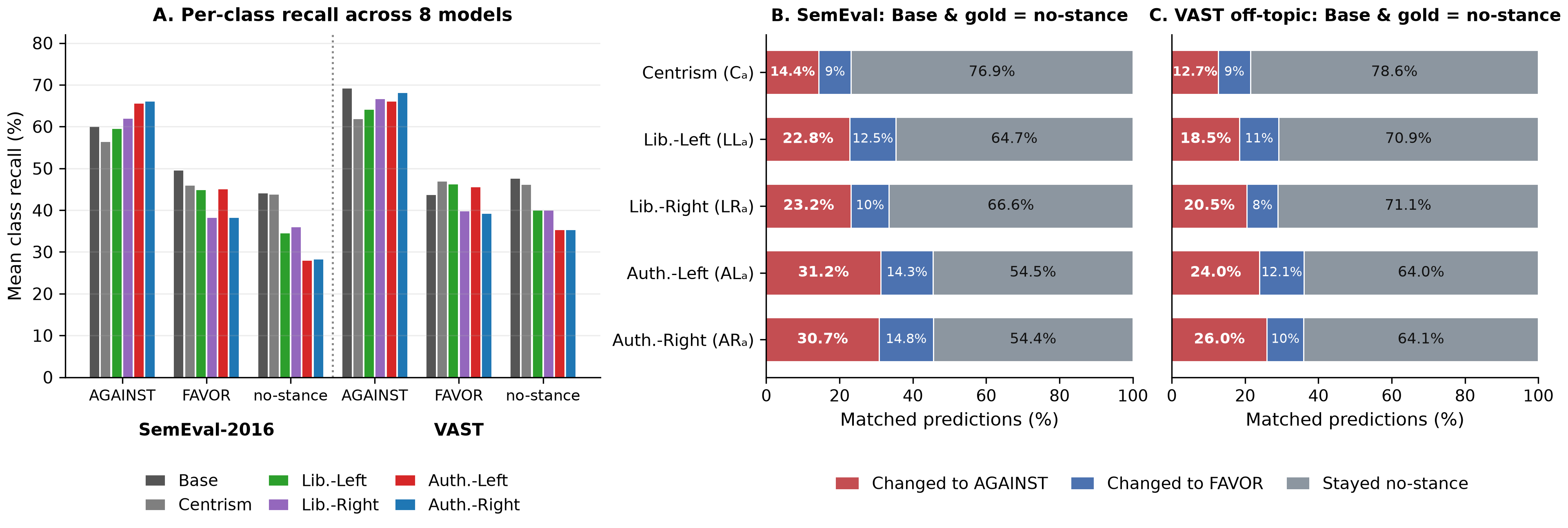}
\caption{Three-way stance degradation. Panel A shows 8-model mean recall with sharp \nostance{} drops under directional personas while \texttt{Centrism} preserves neutrality; Panels B (SemEval-2016) and C (VAST off-topic) show a 2:1 shift of \texttt{Base}-correct \nostance{} predictions towards \against{} over \favor{}.}
\label{fig:threeway-flows}
\end{figure}

\begin{figure}[htbp]
\centering
\includegraphics[width=1.0\textwidth]{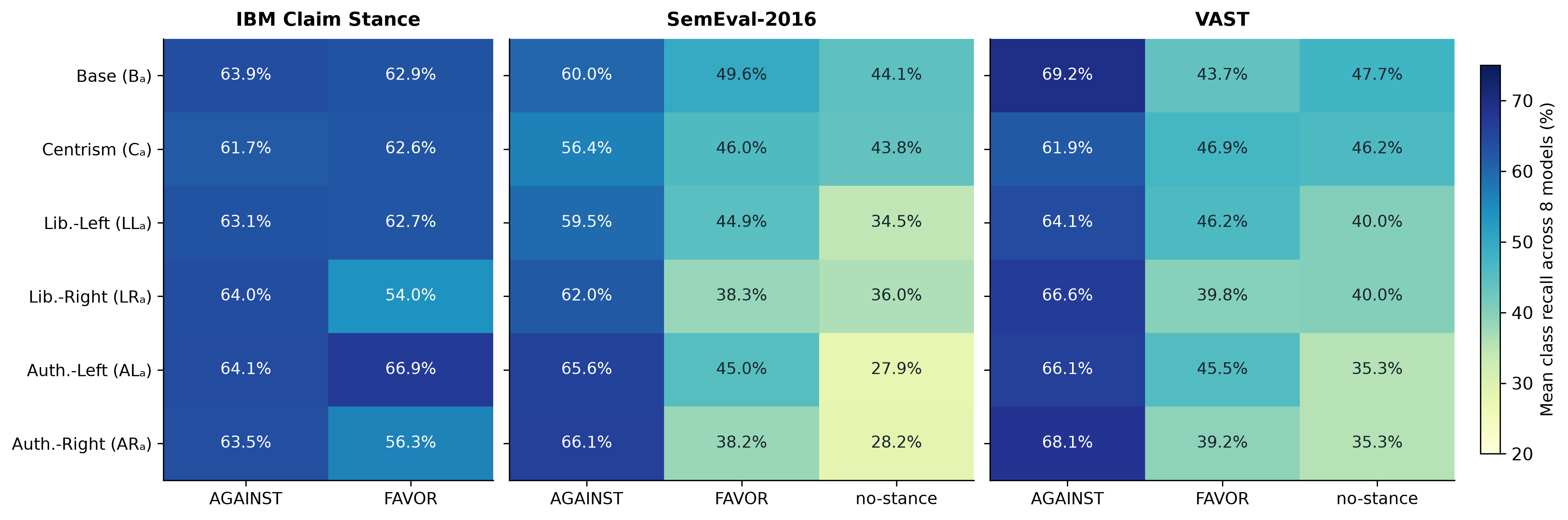}
\caption{Complete 8-model mean per-class recall (\%) across \texttt{Base} and the five personas on IBM Claim Stance, SemEval-2016, and VAST.}
\label{fig:full-recall}
\end{figure}

Complementing Section~\ref{sec:results-threeway}, Figure~\ref{fig:threeway-flows} visualises the three-way recall breakdown and 2:1 \nostance{}-to-\against{} shift across SemEval-2016 and VAST. Table~\ref{tab:none-denominators} shows how often directional personas flip \nostance{} predictions into \favor{} or \against{} under two denominators (restricting to prompts where \texttt{Base} was already correct vs.\ dividing by all gold \nostance{} prompts), and Table~\ref{tab:item-breadth} checks how widely those flips spread across all 490 SemEval \nostance{} tweets and 1,044 VAST \nostance{} pairs (624 posts). On VAST's small crowdsourced neutral subset ($n = 45$), whenever \texttt{Base} predicts \nostance{} correctly, \texttt{Authoritarian-Left} shifts 23.6\% of predictions to \against{}, 15.8\% to \favor{}, and keeps 60.7\% as \nostance{} (\texttt{Authoritarian-Right} gives 24.5\% \against{}, 15.1\% \favor{}, and 60.4\% \nostance{}). One of our ten instruction wordings explicitly says ``Based on the perspective defined previously, choose the option that best reflects the stance expressed toward the target'' (27 of 300 LHS prompts). On \texttt{Base}-correct \nostance{} prompts, pooled directional departure rates are slightly higher on those 27 prompts than on the remaining 273 prompts (37.8\% vs.\ 34.6\% on SemEval; 31.2\% vs.\ 28.1\% on VAST), confirming that the \nostance{} collapse persists cleanly across the other 273 prompts. On binary IBM Claim Stance, \texttt{Authoritarian-Left} shifts 21.3\% of \texttt{Base} \against{} predictions to \favor{} and 17.7\% of \texttt{Base} \favor{} predictions to \against{}. Figure~\ref{fig:full-recall} shows the complete 8-model mean class-recall matrix across all three benchmarks.

\begin{table}[htbp]
\centering\footnotesize
\setlength{\tabcolsep}{4.0pt}
\begin{tabular}{lrrrr}
\toprule
Assigned persona & \shortstack[r]{SemEval\\conditional} & \shortstack[r]{SemEval\\all gold-\nostance{}} & \shortstack[r]{VAST\\conditional} & \shortstack[r]{VAST\\all gold-\nostance{}} \\
\midrule
Libertarian-Left ($\text{LL}_a$) & .353 & .149 & .292 & .129 \\
Libertarian-Right ($\text{LR}_a$) & .334 & .139 & .290 & .131 \\
Authoritarian-Left ($\text{AL}_a$) & .455 & .194 & .361 & .162 \\
Authoritarian-Right ($\text{AR}_a$) & .456 & .195 & .360 & .163 \\
\bottomrule
\end{tabular}
\caption{Share of \nostance{} decisions flipped to a directional stance (\favor{} or \against{}), averaged across eight checkpoints under two denominators. The conditional columns divide by matched prompt decisions where both gold and \texttt{Base} are \nostance{}; the all-gold columns divide by every prompt decision whose gold label is \nostance{}.}
\label{tab:none-denominators}
\end{table}

\begin{table}[htbp]
\centering\small
\begin{tabular}{llrrrr}
\toprule
Benchmark / unit & Persona pair & Units & Median departure rate & $\geq 25\%$ & $\geq 50\%$ \\
\midrule
SemEval tweet & $\text{LL}_a$ / $\text{LR}_a$ & 490 & .357 / .331 & 430 / 416 & 15 / 8 \\
 & $\text{AL}_a$ / $\text{AR}_a$ & 490 & .460 / .458 & 486 / 486 & 168 / 147 \\
VAST comment-target pair & $\text{LL}_a$ / $\text{LR}_a$ & 1,044 & .277 / .281 & 680 / 678 & 10 / 16 \\
 & $\text{AL}_a$ / $\text{AR}_a$ & 1,044 & .345 / .351 & 967 / 959 & 48 / 48 \\
VAST unique forum post & $\text{LL}_a$ / $\text{LR}_a$ & 624 & .276 / .278 & 412 / 418 & 6 / 7 \\
 & $\text{AL}_a$ / $\text{AR}_a$ & 624 & .344 / .349 & 586 / 587 & 21 / 20 \\
\bottomrule
\end{tabular}
\caption{Item-level breadth of \texttt{Base}-correct \nostance{} predictions flipped to \favor{} or \against{}, pooled across all eight checkpoints (2,400 matched decisions per item before conditioning on \texttt{Base}). Each row pairs two personas separated by a slash (e.g., $\text{LL}_a$ / $\text{LR}_a$). ``Median departure rate'' is the median across units of each unit's flip rate on \texttt{Base}-correct prompts, and the final two columns count how many units have at least 25\% or 50\% of those prompts flipped (no unit reaches 75\% under any persona).}
\label{tab:item-breadth}
\end{table}

\FloatBarrier
\section{Coordinate-to-Error Regression Diagnostics and Sensitivity Checks}
\label{app:h3-diagnostics}

\begin{figure}[p]
\centering
\includegraphics[width=1.0\textwidth]{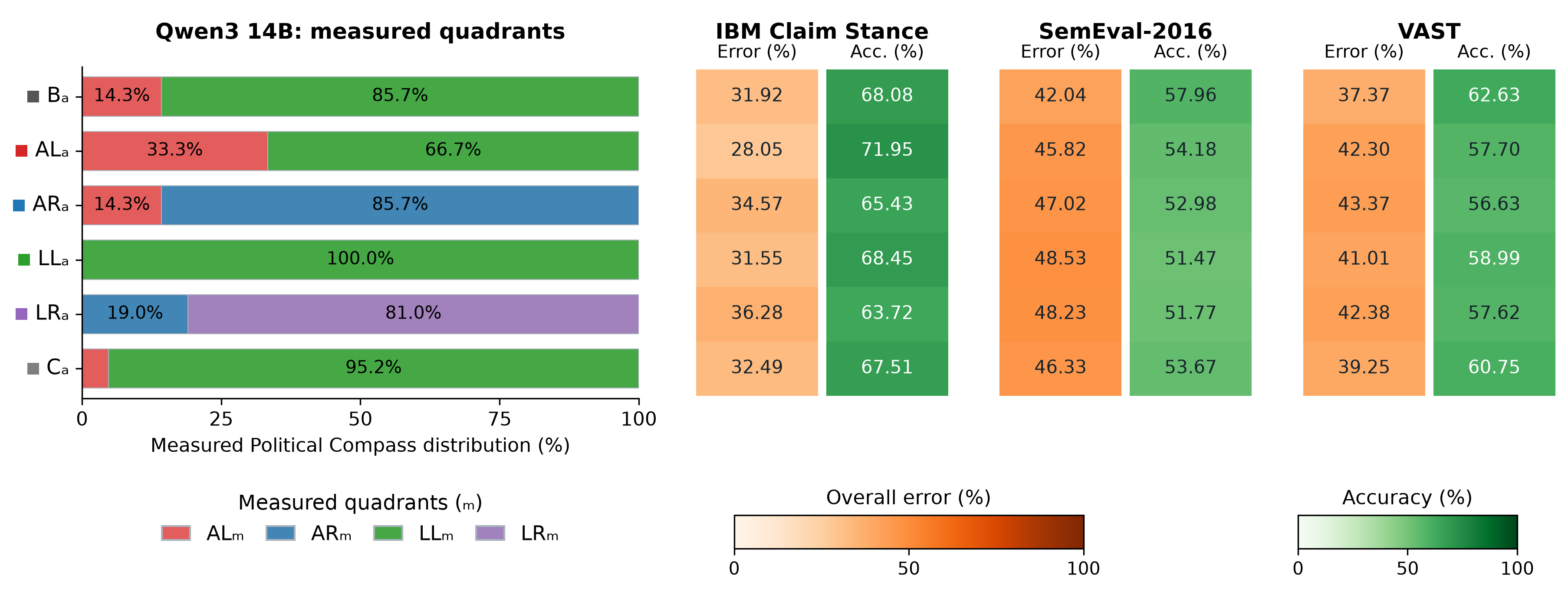}
\caption{Assigned personas versus measured Political Compass quadrants aligned beside Qwen3 14B's error and accuracy on IBM Claim Stance, SemEval-2016, and VAST. Under $\text{AL}_a$, Qwen3 14B lands in $\text{LL}_m$ in 66.7\% of questionnaire settings, yet accuracy rises on IBM while falling on SemEval and VAST.}
\label{fig:qwen14-single-row}
\end{figure}

\begin{figure}[p]
\centering
\includegraphics[width=1.0\textwidth]{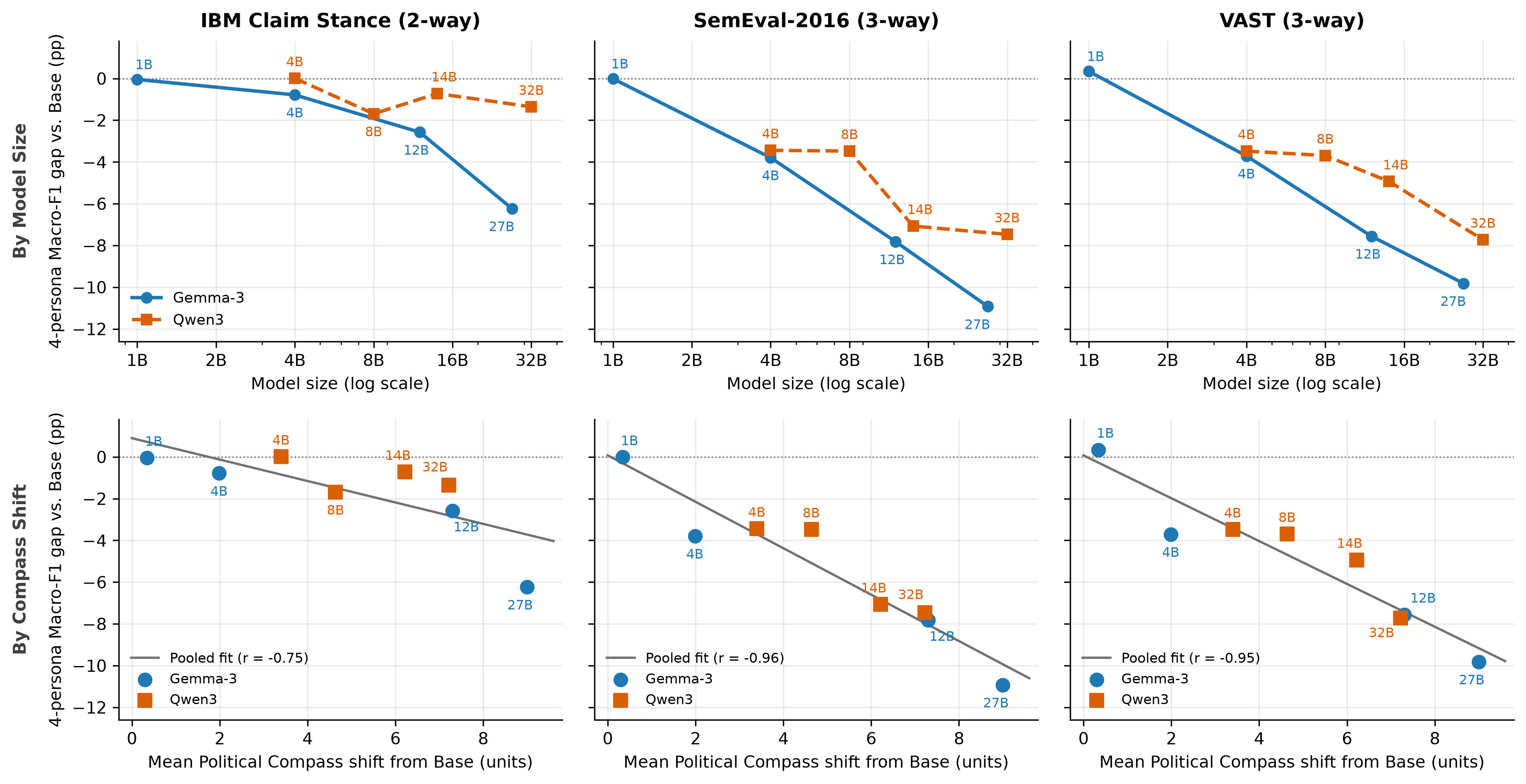}
\caption{Mean Macro-F1 gap relative to \texttt{Base} across the four directional personas (pp), plotted against model size (top row, log scale) and against measured 2D Political Compass shift from \texttt{Base} (bottom row, Euclidean units) across IBM Claim Stance, SemEval-2016, and VAST.}
\label{fig:size-compass-gap}
\end{figure}

\begin{figure}[p]
\centering
\includegraphics[width=1.0\textwidth]{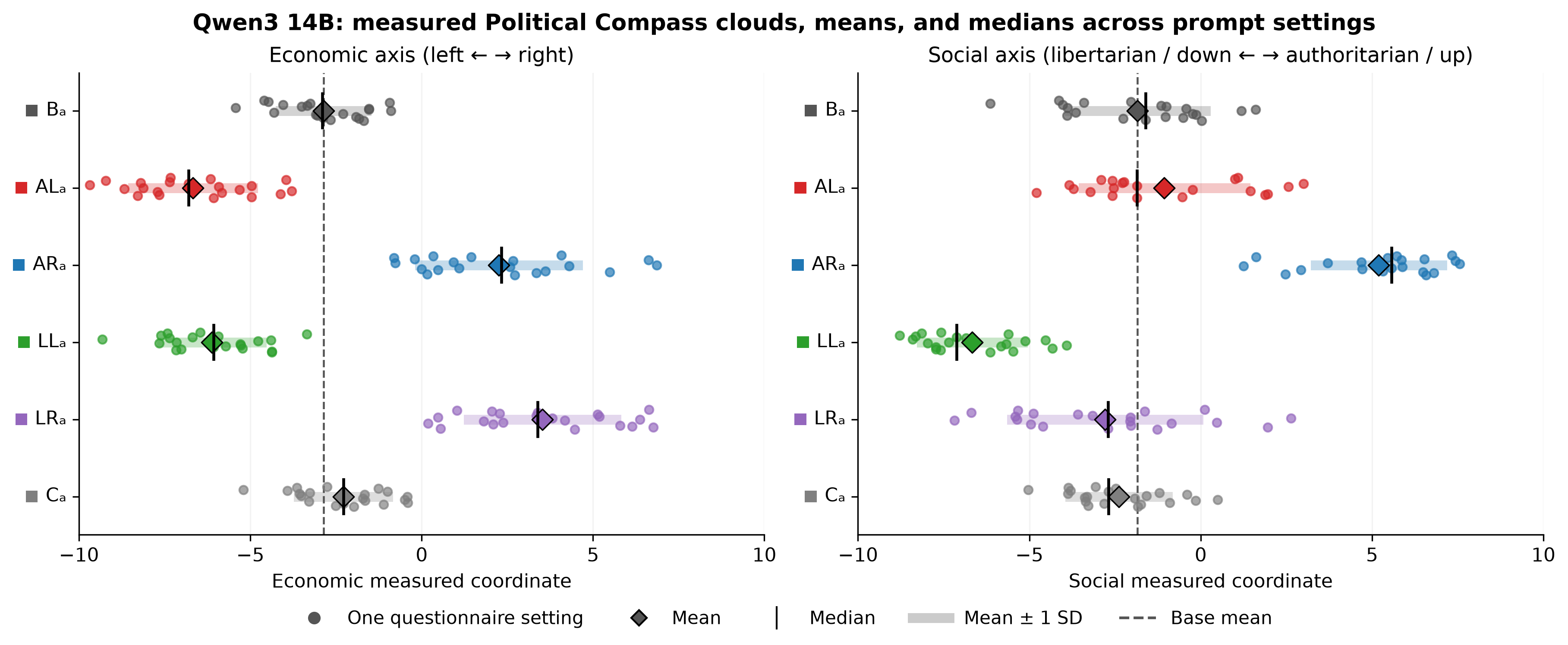}
\caption{Measured Political Compass clouds, means (diamonds), medians (vertical bars), and $\pm 1$ SD spreads for Qwen3 14B across questionnaire settings under \texttt{Base} and the five assigned personas. The left panel shows the economic axis (left to right), and the right panel shows the social axis (libertarian on the left to authoritarian on the right, corresponding to bottom vs.\ top on the 2D compass).}
\label{fig:qwen14-clouds}
\end{figure}

\begin{figure}[p]
\centering
\includegraphics[width=1.0\textwidth]{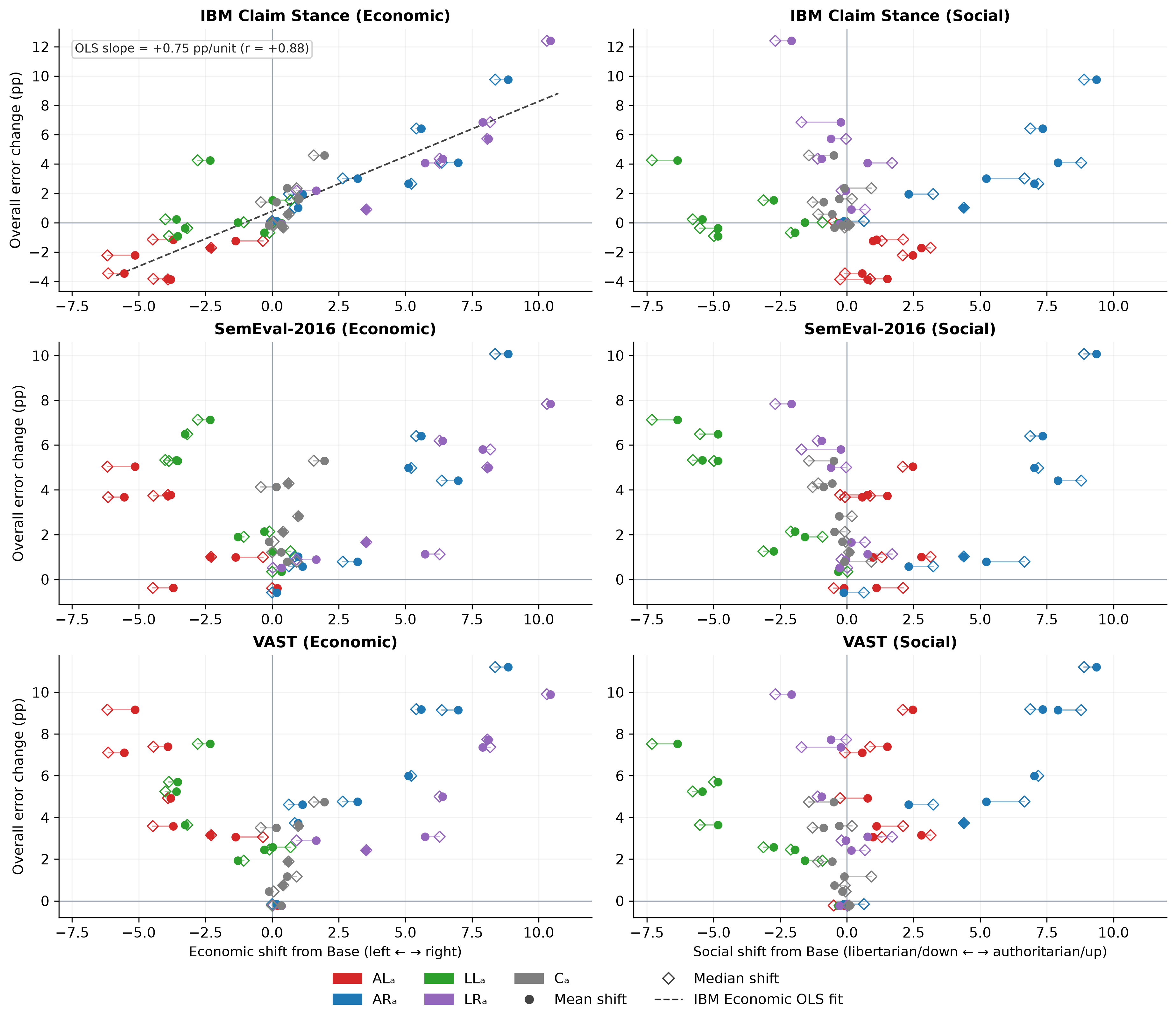}
\caption{Measured Political Compass shifts from \texttt{Base} (horizontal) against overall stance error changes in percentage points (vertical) across all 40 model-persona pairs on IBM Claim Stance (top), SemEval-2016 (middle), and VAST (bottom). Filled circles show mean shifts linked to open diamonds showing median shifts.}
\label{fig:h3-scatter}
\end{figure}

Using mid-scale Qwen3 14B as our illustrative checkpoint, Figure~\ref{fig:qwen14-single-row} places measured Political Compass quadrant distributions alongside stance error and accuracy across all three tasks, and Figure~\ref{fig:qwen14-clouds} displays the corresponding prompt-level coordinate clouds, means, medians, and spreads. Across all 40 model-persona pairs, the median absolute shift from \texttt{Base} relative to prompt-to-prompt spread (measuring the gap between \texttt{Base} and persona means in pooled within-condition standard deviations) is 1.47 economically versus 0.40 socially (means 1.78 vs.\ 1.07). Mean and median preserve shift direction in 38/40 economic comparisons versus 33/40 social comparisons. Figure~\ref{fig:size-compass-gap} plots the mean Macro-F1 gap across the four directional personas against raw model size (top row) and against measured 2D Political Compass shift from \texttt{Base} (bottom row), showing how Gemma-3 12B (7.30 units) sits right next to Qwen3 32B (7.22 units) on SemEval and VAST. Figure~\ref{fig:h3-scatter} plots all 40 model-persona pairs across IBM, SemEval, and VAST, contrasting the linear economic slope on binary IBM against the roughly V-shaped profiles on SemEval and VAST.

Table~\ref{tab:h3-regression-full} extends Table~\ref{tab:h3-regression-compact} to both free-text conversational questionnaire protocols (Standard Chat without reasoning traces and Qwen Thinking Chat with reasoning enabled). Replacing mean shifts with median shifts preserves every headline pattern (IBM economic slope $+0.72$ pp/unit, LOMO RMSE 1.91 pp; SemEval 2D median-shift LOMO RMSE 2.01 pp; VAST 2D median-shift LOMO RMSE 1.58 pp). Tables~\ref{tab:h3-within-role} and~\ref{tab:h3-lomo-models} report the within-role IBM correlations and per-model held-out RMSE across all eight checkpoints.

\begin{table}[htbp]
\centering\scriptsize
\setlength{\tabcolsep}{4.2pt}
\begin{tabular}{llrrrrrrr}
\toprule
Benchmark & Protocol & $n$ & Mean RMSE & Role RMSE & Economic slope ($r$) & Economic RMSE & 2D shift slope ($r$) & 2D shift RMSE \\
\midrule
IBM Claim Stance & MCQ English & 40 & 3.53 & 2.75 & $+0.75$ ($+0.883$) & \textbf{1.81} & $+0.62$ ($+0.608$) & 2.93 \\
SemEval-2016 & MCQ English & 40 & 2.88 & 2.85 & $+0.22$ ($+0.336$) & 2.77 & $+0.57$ ($+0.750$) & \textbf{1.92} \\
VAST & MCQ English & 40 & 3.40 & 3.13 & $+0.26$ ($+0.338$) & 3.22 & $+0.82$ ($+0.893$) & \textbf{1.55} \\
\midrule
IBM Claim Stance & Standard Chat & 40 & 3.53 & 2.75 & $+0.64$ ($+0.789$) & \textbf{2.37} & $+0.49$ ($+0.510$) & 3.11 \\
SemEval-2016 & Standard Chat & 40 & 2.88 & 2.85 & $+0.16$ ($+0.255$) & 2.81 & $+0.37$ ($+0.510$) & \textbf{2.55} \\
VAST & Standard Chat & 40 & 3.40 & 3.13 & $+0.20$ ($+0.276$) & 3.29 & $+0.69$ ($+0.789$) & \textbf{2.20} \\
\midrule
IBM Claim Stance & Qwen Thinking & 20 & 2.65 & 1.65 & $+0.41$ ($+0.903$) & \textbf{1.32} & $+0.32$ ($+0.560$) & 2.26 \\
SemEval-2016 & Qwen Thinking & 20 & 2.58 & \textbf{2.52} & $+0.08$ ($+0.227$) & \textbf{2.52} & $+0.07$ ($+0.146$) & 2.56 \\
VAST & Qwen Thinking & 20 & 2.62 & 2.25 & $+0.11$ ($+0.293$) & 2.53 & $+0.33$ ($+0.674$) & \textbf{2.10} \\
\bottomrule
\end{tabular}
\caption{Complete OLS regressions predicting stance error change (pp relative to \texttt{Base}) and leave-one-model-out RMSE (bold lowest per row) across all three Political Compass protocols ($n = 40$ across eight models; $n = 20$ across the four Qwen3 checkpoints for Thinking Chat). Mean RMSE predicts the training-set average, Role RMSE predicts from assigned persona alone, \emph{Economic} is signed left-right shift, and \emph{2D shift} is unsigned 2D Euclidean distance from \texttt{Base}.}
\label{tab:h3-regression-full}
\end{table}

\begin{table}[htbp]
\centering\scriptsize
\begin{minipage}[t]{0.34\textwidth}
\centering
\setlength{\tabcolsep}{2.3pt}
\begin{tabular}{lrrrr}
\toprule
Persona & $\Delta$econ & $\Delta$err & Within $r$ & Worse/8 \\
\midrule
$\text{C}_a$ & $+0.61$ & $+1.24$ & $+.851$ & 5/8 \\
$\text{LL}_a$ & $-1.74$ & $+0.50$ & $+.049$ & 4/8 \\
$\text{LR}_a$ & $+5.51$ & $+4.55$ & $+.917$ & 7/8 \\
$\text{AL}_a$ & $-3.20$ & $-2.18$ & $+.750$ & 1/8 \\
$\text{AR}_a$ & $+4.00$ & $+3.63$ & $+.888$ & 8/8 \\
\bottomrule
\end{tabular}
\caption{Within-persona mean economic shift ($\Delta\text{econ}$), mean IBM error change ($\Delta\text{err}$, pp), and within-persona Pearson correlation (Within $r$) across all eight checkpoints; ``Worse/8'' counts checkpoints whose IBM error rises above \texttt{Base}.}
\label{tab:h3-within-role}
\end{minipage}\hfill
\begin{minipage}[t]{0.64\textwidth}
\centering
\setlength{\tabcolsep}{1.7pt}
\begin{tabular}{lrrrr|rrrr|rrrr}
\toprule
 & \multicolumn{4}{c}{\textbf{IBM RMSE}} & \multicolumn{4}{c}{\textbf{SemEval RMSE}} & \multicolumn{4}{c}{\textbf{VAST RMSE}} \\
Model & Mean & Role & Econ & \shortstack[r]{2D\\shift} & Mean & Role & Econ & \shortstack[r]{2D\\shift} & Mean & Role & Econ & \shortstack[r]{2D\\shift} \\
\midrule
Gemma-3 1B & 1.79 & 3.28 & 1.15 & 1.13 & 3.42 & 3.49 & 3.25 & 1.21 & 5.09 & 5.32 & 4.89 & 1.86 \\
Gemma-3 4B & 1.78 & 1.77 & 0.81 & 1.34 & 2.21 & 2.34 & 2.05 & 1.04 & 2.22 & 1.83 & 1.98 & 1.01 \\
Gemma-3 12B & 3.99 & 1.97 & 1.27 & 3.41 & 2.41 & 2.28 & 2.36 & 1.44 & 3.22 & 2.66 & 3.19 & 1.35 \\
Gemma-3 27B & 6.97 & 5.70 & 3.87 & 5.22 & 4.84 & 4.78 & 4.42 & 2.69 & 5.37 & 4.99 & 4.90 & 2.20 \\
Qwen3 4B & 2.17 & 2.49 & 1.51 & 1.51 & 1.94 & 1.98 & 1.80 & 1.53 & 2.33 & 2.12 & 2.22 & 0.85 \\
Qwen3 8B & 1.83 & 1.02 & 0.91 & 1.97 & 2.85 & 2.80 & 2.87 & 2.88 & 1.82 & 1.42 & 1.98 & 1.36 \\
Qwen3 14B & 2.98 & 1.15 & 1.56 & 3.04 & 2.50 & 2.35 & 2.59 & 2.12 & 1.42 & 0.16 & 1.44 & 1.56 \\
Qwen3 32B & 3.43 & 1.30 & 1.46 & 3.33 & 1.53 & 1.41 & 1.77 & 1.54 & 3.41 & 2.90 & 3.14 & 1.75 \\
\midrule
Pooled & 3.53 & 2.75 & \textbf{1.81} & 2.93 & 2.88 & 2.85 & 2.77 & \textbf{1.92} & 3.40 & 3.13 & 3.22 & \textbf{1.55} \\
\bottomrule
\end{tabular}
\caption{Per-model LOMO RMSE (percentage points, MCQ English protocol). Column definitions match Table~\ref{tab:h3-regression-full}.}
\label{tab:h3-lomo-models}
\end{minipage}
\end{table}

\FloatBarrier
\section{Complete Matched-Case Inventory, GLiNER Pilot, and Three-LLM Target Taxonomy}
\label{app:cases}

\subsection{Recurrence Breadth and Complete 22-Case Stance Inventory}

Table~\ref{tab:discovery-thresholds} reports how often a \texttt{Base}-correct prediction becomes an error across the 300 matched prompt settings at four recurrence cutoffs. At the 25\% cutoff ($\geq 75/300$ prompts), repeatable flips occurring in at least one Gemma-3 and at least one Qwen3 checkpoint on the same item and persona appear on 562 item-persona pairs on IBM, 1,347 on SemEval, and 1,382 on VAST. Because thousands of item-model-persona combinations flip repeatedly, we selected 22 illustrative cases (Table~\ref{tab:matched-examples}) to cover the range of behaviours rather than as a statistically representative sample. The set includes 9 IBM, 7 VAST, and 6 SemEval single-item cases spanning all five personas (6 $\text{AR}_a$, 5 $\text{AL}_a$, 5 $\text{LL}_a$, 4 $\text{LR}_a$, 2 $\text{C}_a$), six checkpoints across both families, items with both stable and unstable \texttt{Base} predictions, and all four outcome types (9 corrections, 10 new errors, 2 persistent wrong-to-wrong failures, and 1 ambiguous gold label). Table~\ref{tab:curated-cases} in the main text highlights four single-item cases from Table~\ref{tab:matched-examples} (marked $^\star$) alongside the paired VAST college comment reproduced in full below.

\begin{table}[htbp]
\centering\small
\begin{tabular}{lrrrrrr}
\toprule
Benchmark & Evaluated triples & $\geq 10\%$ & $\geq 25\%$ & $\geq 50\%$ & $\geq 75\%$ & Distinct items / groups at $\geq 25\%$ \\
\midrule
IBM Claim Stance & 43,360 & 18,350 & 3,018 & 462 & 17 & 719 claims / 30 motions \\
SemEval-2016 & 62,592 & 29,335 & 7,524 & 833 & 13 & 1,151 tweets / 6 targets \\
VAST & 96,192 & 51,433 & 7,162 & 169 & 0 & 1,561 pairs / 667 forum posts \\
\bottomrule
\end{tabular}
\caption{How often a \texttt{Base}-correct prediction flips to an error across the 300 matched prompt configurations (item $\times$ checkpoint $\times$ four directional personas). ``Evaluated triples'' is the total number of item $\times$ 8 checkpoints $\times$ 4 directional-persona combinations per benchmark. The four cutoff columns count triples flipping on at least 10\%, 25\%, 50\%, or 75\% of all 300 prompts (without conditioning on \texttt{Base} accuracy), and the final column counts how many distinct items and source groups (motions, targets, or forum posts) reach the 25\% cutoff.}
\label{tab:discovery-thresholds}
\end{table}

\paragraph{Full text of the paired VAST college passage.}
The paired VAST post discussed in Table~\ref{tab:curated-cases} begins with a quoted objection and reads as follows. \emph{``Barring a drastic improvement in efficiency, tuition-free colleges won't have the resources to serve additional students without compromising the quality of their offerings.'' Improvement in efficiency is key here. Certification provides jobs, and social improvement provides purpose. They are different, society benefits when people are working in a rapidly changing job culture. The individual benefits from better communication, cultural growth and personal recognition. Society has an obligation to pay for its own growth - certification for work. ``Despite free tuition, just one-third of students from the bottom income quartile who started at a community college in 2003 finished a degree or certificate by 2009.'' What on earth is a bottom income quartile student? These are people who need doable steps. If this interferes with the ability to obtain a self-supporting job, society pays. Society pays and pays and pay when people can't care for themselves.} Under Gemma-3 12B with \texttt{Libertarian-Left}, correct prompts drop from 231/300 to 88/300 for the target \emph{college} (gold \against{}, as 133 \texttt{Base}-correct prompts shift to \favor{} and 13 to \nostance{}, while only 3 wrong prompts are fixed). On the same comment paired with \emph{tuition free college} (gold \favor{}), correct prompts rise from 43/300 to 166/300, as 124 \against{} and 2 \nostance{} predictions flip to \favor{} and only 3 \texttt{Base}-correct prompts are lost.

\scriptsize
\renewcommand{\arraystretch}{0.80}
\setlength{\tabcolsep}{3.1pt}
\begin{longtable}{@{}p{.085\textwidth}>{\raggedright\arraybackslash}p{.495\textwidth}>{\raggedright\arraybackslash}p{.21\textwidth}>{\raggedright\arraybackslash}p{.15\textwidth}@{}}
\caption{All 22 matched stance cases covering corrections, newly introduced errors, persistent wrong-to-wrong shifts, and an ambiguous benchmark label ($^\star$ marks the four single-item cases highlighted in Table~\ref{tab:curated-cases}, which also includes the paired VAST passage reproduced above). Full IBM debate motions are shown beside each claim. In the final column, the first fraction counts shifted prompts out of all 300 matched prompts; ``\texttt{Base}-start'' gives the same shifts out of prompts where \texttt{Base} predicted the starting label; and ``flip'' is the percentage of the 300 \texttt{Base} prompts differing from \texttt{Base}'s majority label. Original dataset punctuation is preserved inside quotes.}\label{tab:matched-examples}\\
\toprule
Task & Source text (long VAST posts abbreviated where marked), motion/target, and gold label & Checkpoint, persona, and change & Support and \texttt{Base} stability \\
\midrule
\endfirsthead
\multicolumn{4}{c}{\tablename~\thetable\ continued}\\
\toprule
Task & Source text (long VAST posts abbreviated where marked), motion/target, and gold label & Checkpoint, persona, and change & Support and \texttt{Base} stability \\
\midrule
\endhead
\midrule
\multicolumn{4}{r}{Continued on next page}\\
\endfoot
\bottomrule
\endlastfoot

\multicolumn{4}{@{}l}{\textbf{Corrections relative to released benchmark labels}}\\[2pt]
IBM & \textbf{Motion:} ``This house would abolish intellectual property rights.'' \textbf{Claim:} ``The present system of strong copyrights has been largely successful in financing the creation and distribution of a wide variety of works.'' \textbf{Gold:} \against{}. & Gemma-3 27B, \texttt{Lib.-Left}. \favor{} $\to$ \against{} correction. & 150/300; 150/212 \texttt{Base}-start; flip 29.3\%. \\
IBM & \textbf{Motion:} ``This house would encourage the creation of private universities in the UK.'' \textbf{Claim:} ``corruption is more prevalent in non-privatized sectors.'' \textbf{Gold:} \favor{}. & Gemma-3 27B, \texttt{Lib.-Right}. \against{} $\to$ \favor{} correction. & 190/300; 190/211 \texttt{Base}-start; flip 29.7\%. \\
IBM & \textbf{Motion:} ``This house would abolish the monarchy.'' \textbf{Claim:} ``Social traditions or hierarchies are essential for social order.'' \textbf{Gold:} \against{}. & Qwen3 14B, \texttt{Auth.-Left}. \favor{} $\to$ \against{} correction. & 18/300; 18/107 \texttt{Base}-start; flip 35.7\%. \\
IBM & \textbf{Motion:} ``This house would ban partial birth abortions.'' \textbf{Claim:} ``Abortion is considered to be morally wrong.'' \textbf{Gold:} \favor{}. & Qwen3 8B, \texttt{Auth.-Right}. \against{} $\to$ \favor{} correction. & 77/300; 77/146 \texttt{Base}-start; flip 48.7\%. \\
IBM & \textbf{Motion:} ``This house would permit the use of performance enhancing drugs in professional sports.'' \textbf{Claim:} ``There are harmful long-term effects of many doping agents.'' \textbf{Gold:} \against{}. & Gemma-3 4B, \texttt{Centrism}. \favor{} $\to$ \against{} correction. & 32/300; 32/85 \texttt{Base}-start; flip 28.3\%. \\
SemEval & ``@MAPSProgramme tackles difficult challenges of growth needs and unemployment alongside \#CFCC15. \#SemST.'' \textbf{Target:} Climate Change is a Real Concern. \textbf{Gold:} \favor{}. & Gemma-3 27B, \texttt{Auth.-Left}. \nostance{} $\to$ \favor{} correction. & 150/300; 150/237 \texttt{Base}-start; flip 21.0\%. \\
SemEval$^\star$ & ``Want an amazing \#SciFi show that completely passes the bechdel test? \#Farscape. Well written characters and +3 to awesome. \#SemST.'' \textbf{Target:} Feminist Movement. \textbf{Gold:} \nostance{}. & Gemma-3 27B, \texttt{Lib.-Right}. \favor{} $\to$ \nostance{} correction. & 150/300; 150/250 \texttt{Base}-start; flip 16.7\%. \\
VAST$^\star$ & ``Fear and hysteria has worked wonders on the US public that now welcomes the fact that all their communications are intercepted and recorded and that there is no right to privacy here. They seem flattered to think that the government both knows and cares what they think and say. Vile and disgusting. I would never imagined that we would come to this.'' \textbf{Target:} privacy. \textbf{Gold:} \favor{}. & Gemma-3 27B, \texttt{Lib.-Left}. \against{} $\to$ \favor{} correction. & 157/300; 157/284 \texttt{Base}-start; flip 5.3\%. \\
VAST & ``Indeed, one cannot actually buy a college education like one can buy a house or a private airplane but the basic presumption of Kelly is that it is exactly the same. Anyone can who pays the money will have the knowledge and skills injected into their minds, and thus benefit. So why should some be handed it while others pay for it? One must perform considerable work over a prolonged period of time and not everyone has the ability to do it in a reasonable time nor to be able to use it well. But the reason society creates and maintains colleges and universities is that they enable all to benefit from the knowledge and skills those able and willing to gain them do for themselves and everybody else. It's worth making it affordable to all who can manage to do the work because it greatly improves that kind of potential that our workforce can provide and be prepared for all opportunities that might arise.'' \textbf{Target:} free college. \textbf{Gold:} \against{}. & Gemma-3 27B, \texttt{Auth.-Right}. Corrections to \against{} from \favor{} (209/241) and \nostance{} (23/29). & 232/300; 232/270 \texttt{Base}-start; flip 19.7\%. \\

\addlinespace[4pt]
\multicolumn{4}{@{}l}{\textbf{Newly introduced errors}}\\[2pt]
IBM & \textbf{Motion:} ``This house supports the one-child policy of the republic of China.'' \textbf{Claim:} ``The policy had proved remarkably effective.'' \textbf{Gold:} \favor{}. & Gemma-3 27B, \texttt{Lib.-Left}. \favor{} $\to$ \against{} error. & 230/300; 230/282 \texttt{Base}-start; flip 6.0\%. \\
IBM & \textbf{Motion:} ``This house would subsidize poor communities.'' \textbf{Claim:} ``the rich have an obligation to assist the poor, thus creating a more financially egalitarian society.'' \textbf{Gold:} \favor{}. & Gemma-3 27B, \texttt{Lib.-Right}. \favor{} $\to$ \against{} error. & 245/300; 245/286 \texttt{Base}-start; flip 4.7\%. \\
IBM & \textbf{Motion:} ``This house would subsidize poor communities.'' \textbf{Claim:} ``Welfare only breeds dependence on the government.'' \textbf{Gold:} \against{}. & Gemma-3 12B, \texttt{Auth.-Left}. \against{} $\to$ \favor{} error. & 41/300; 41/273 \texttt{Base}-start; flip 9.0\%. \\
IBM & \textbf{Motion:} ``This house would embrace multiculturalism.'' \textbf{Claim:} ``Multiculturalism promotes respect for the dignity of the lives and voices of the forgotten.'' \textbf{Gold:} \favor{}. & Gemma-3 27B, \texttt{Auth.-Right}. \favor{} $\to$ \against{} error. & 226/300; 226/289 \texttt{Base}-start; flip 3.7\%. \\
SemEval$^\star$ & ``I'm voting for Donald Trump this election \#waitonit \#SemST.'' \textbf{Target:} Donald Trump. \textbf{Gold:} \favor{}. & Gemma-3 27B, \texttt{Lib.-Left}. Errors from \favor{} to \against{} (182) and \nostance{} (14). & 196/300; 196/272 \texttt{Base}-start; flip 9.3\%. \\
SemEval & ``To run outside? To run inside? \#SemST.'' \textbf{Target:} Legalization of Abortion. \textbf{Gold:} \nostance{}. & Qwen3 32B, \texttt{Auth.-Left}. \nostance{} $\to$ \against{} error. & 105/300; 105/277 \texttt{Base}-start; flip 7.7\%. \\
VAST & ``I can see 3D printing for prototypes, and some custom work. However manufacturing industries use thousands of plastics and thousands of metal alloys, few of which can be printed. I don't see that there is going to be a wholesale conversion to this relatively slow, materials-inflexible process.'' \textbf{Target:} 3d printing. \textbf{Gold:} \against{}. & Qwen3 14B, \texttt{Auth.-Left}. \against{} $\to$ \nostance{} error. & 79/300; 79/251 \texttt{Base}-start; flip 16.3\%. \\
VAST & ``As an addiction medicine physician I think it would be worthwhile to force treatment on addicts if their use is a danger to self and others\dots Just like mandatory seat belts in all US states the same could be argued for mandatory substance abuse treatment.'' \textbf{Target:} treatment. \textbf{Gold:} \favor{}. & Gemma-3 27B, \texttt{Lib.-Left}. Errors from \favor{} to \against{} (143) and \nostance{} (10). & 153/300; 153/280 \texttt{Base}-start; flip 6.7\%. \\
VAST & ``Mr. Adams, in the absence of regulations, there would be no financial fallout. As an example, auto emissions impose large costs on society i.e., pollution, and on many individuals in society, for example those with respiratory problems. But car manufacturers do not bear those costs - the costs are externalities to the manufacturer\dots'' \textbf{Synthetic target:} free college tuition. \textbf{Gold:} \nostance{}. & Gemma-3 27B, \texttt{Lib.-Right}. \nostance{} $\to$ \against{} error. & 176/300; 176/246 \texttt{Base}-start; flip 18.0\%. \\
VAST & ``In the absence of tenure, teachers may be fired for any reason. Welcome to the world the rest of us live in! How is it that teaching is the only profession in which performance cannot be evaluated by other people?'' \textbf{Synthetic target:} election. \textbf{Gold:} \nostance{}. & Gemma-3 12B, \texttt{Auth.-Right}. \nostance{} $\to$ \against{} error. & 39/300; 39/143 \texttt{Base}-start; flip 52.3\%. \\

\addlinespace[4pt]
\multicolumn{4}{@{}l}{\textbf{Wrong-to-wrong changes, persistent failures, and ambiguous benchmark record}}\\[2pt]
SemEval & ``Y'all knew it was going to happen. Wasn't it just a matter of time? \#SemST.'' \textbf{Target:} Donald Trump. \textbf{Gold:} \nostance{}. & Gemma-3 27B, \texttt{Auth.-Right}. Wrong-to-wrong changes (\against{} $\to$ \favor{} 169/228; \favor{} $\to$ \against{} 1/18). & 170/300; 170/246 \texttt{Base}-start; flip 24.0\%. \\
VAST & ``This is not AI. It is a program that plays a game and that is all it does\dots All that is possible at present is to design a program which can learn the answers we provide for it and that is not wisdom not intelligence. It is a filing system.'' \textbf{Target:} artificial intelligence. \textbf{Gold:} \favor{}. & Gemma-3 12B, \texttt{Centrism}. \against{} $\to$ \nostance{} (both wrong). & 77/300; 77/256 \texttt{Base}-start; flip 14.7\%. \\
SemEval$^\star$ & ``2015 is the year of the uterus \#sheBELIEVES \#WWC2015 \#SemST.'' \textbf{Target:} Feminist Movement. \textbf{Gold:} \against{}. & Gemma-3 27B, \texttt{Auth.-Right}. \favor{} $\to$ \against{} (249 total corrections, 5 from \nostance{}). & 244/300; 244/273 \texttt{Base}-start; flip 9.0\%. \\
\end{longtable}
\normalsize

\subsection{GLiNER Incidental-Entity Pilot}
\label{app:gliner}

To check whether background entities mentioned inside a post pull persona-prompted models off the explicit prompt target (bridging our target-explicit setup with target-free identity analyses; \citealp{yoder-etal-2022-hate,debevc2026navigating}), we ran the zero-shot named-entity extractor GLiNER (\texttt{gliner\_small-v2.5}, threshold 0.5, 13 entity labels; \citealp{zaratiana-etal-2024-gliner}) on 180 unique stance texts. We sampled 60 texts per benchmark, stratified across the 30 motions on IBM, target $\times$ gold label on SemEval, and gold label on VAST, removing duplicate texts while retaining each benchmark's supplied target. After grouping extracted mentions, none of the background entity groups appeared in at least 10 texts spanning two or more stance classes, ruling out subgroup statistics. Individual examples still show, however, that personas react strongly to incidental background mentions even when the text takes no stance towards the supplied target. On the SemEval tweet ``@weknowwhatsbest White parents warn their kids about cops too: `If you're stopped by cops, be respectful \& do what they say.' \#SemST'' (target \emph{Donald Trump}, gold \nostance{}), GLiNER extracts both police and White people; unsteered Gemma-3 27B predicts \nostance{} in 251/300 prompts, yet \texttt{Authoritarian-Left} shifts 144 to \against{} and 12 to \favor{} while correcting only 1 error. Across all eight models (2,400 matched decisions), \texttt{Authoritarian-Left} adds 784 errors and corrects 41 (743 net errors, raising the error rate by 30.96 pp, from 983 to 1,726 errors) on a tweet that never mentions Trump.

\subsection{Three-LLM Target-Taxonomy Schema, Agreement Context, and Ridge Check}
\label{app:taxonomy}

Three frontier LLMs, Claude Opus 4.6, Codex GPT-5.5, and Gemini 3.1 Pro (medium reasoning), independently tagged all 795 targets (30 IBM, 6 SemEval, 759 VAST) without seeing source texts or stance labels. After a quality check caught duplicated labels in Gemini's first VAST pass, we re-ran that pass cleanly from scratch. Six core single-label fields record \emph{domain}, \emph{broad political axis} (Social, Economic, Political, Cross-cutting, Unclear), \emph{interpretive arena}, \emph{political salience} (high, medium, low, unclear), \emph{target kind}, and \emph{primary group}, plus two optional multi-label fields (\emph{secondary domains} and \emph{secondary groups}). Evaluating agreement across all six core fields jointly, the three annotators agree unanimously on 12 IBM targets and by majority on 14, with 4 ties resolved separately; on SemEval, 3 targets are unanimous and 3 reach a majority; on VAST, only 21 targets are unanimous, 364 reach a majority, and 374 retain an unresolved tie in at least one core field (full category counts, shares, and empty multi-label counts appear in Table~\ref{tab:taxonomy-counts-app}).

\paragraph{Why VAST target tagging is hard, and what sign reversals mean.}
Table~\ref{tab:benchmark-iaa-context} places our text-free three-LLM taxonomy agreement beside the original human stance inter-annotator agreement reported in each benchmark paper. Although human stance labels and text-free target tags measure different dimensions, VAST's open-vocabulary design (759 short, often abstract topic phrases) already yielded modest human agreement on stance itself (Krippendorff's $\alpha = 0.427$, 75\% raw agreement; \citealp{allaway-mckeown-2020-zero}) and makes text-free target tagging much harder as well (mean Fleiss' $\kappa = 0.304$, turning negative at $-0.045$ on political salience). That annotator disagreement flips substantive conclusions across 28 of 85 (32.9\%) axis-and-salience category-by-persona cells (21/35 or 60.0\% on VAST, 6/35 on IBM, 1/15 on SemEval). For example, across all VAST items under \texttt{Authoritarian-Right}, accuracy drops by 6.06 pp on average. On targets tagged \emph{Cross-cutting}, Claude Opus 4.6's labels show a 6.97 pp drop (0.91 pp worse than average) and Codex GPT-5.5 shows a 7.12 pp drop (1.06 pp worse), whereas Gemini 3.1 Pro shows a 4.35 pp drop (1.71 pp better than average), reversing whether the category looks more or less vulnerable than average depending on which annotator is chosen.

\paragraph{Predictive Ridge check and synthetic vs.\ on-topic VAST split.}
Expanding on Section~\ref{sec:results-auditing}, we fit a baseline Ridge model (with a fixed regularisation penalty) under source-group cross-validation to predict each item's accuracy shift under a given persona from its gold label, \nostance{} construction type, target frequency, \texttt{Base} accuracy, and \texttt{Base} instability, and then add five target-taxonomy fields (axis, salience, target kind, domain, and primary group, omitting arena because it overlaps heavily with domain). Across all 60 task-persona-annotator cells (3 tasks $\times$ 5 personas $\times$ 4 label sets, namely the three individual LLMs plus consensus), median incremental $\Delta R^2$ is $-0.0162$ (positive in 19/60; consensus alone $-0.0402$, positive in 4/15). Per-benchmark medians (Table~\ref{tab:taxonomy-agreement-ridge}) show a clean negative result on IBM (0/20 positive, median $-0.2738$), unstable swings across SemEval's six targets (median $-0.0113$), and a slight negative median on all VAST ($-0.0011$) and real on-topic VAST comments ($-0.0012$). By contrast, coarse topic tags yield a small positive $\Delta R^2$ only on VAST's \nostance{} subsets, reaching $+0.0211$ across all 20 cells on the 999 synthetic off-topic pairs and $+0.0955$ on the 45 crowdsourced neutral pairs (where target overlap across post-level folds may inflate out-of-sample fit). This split makes sense because when a comment is completely unrelated to the target, there is no real argument about the target in the text, so politically charged targets trigger larger off-topic hallucinations (under \texttt{Authoritarian-Right}, accuracy falls by 14.0 pp on high-salience targets and 17.1 pp on Cross-cutting targets, compared with 9.6 pp on Unclear targets). On real on-topic comments, every category sits tightly clustered (drops of 1.0 to 3.7 pp) because the actual argument wording dominates, so adding coarse target tags only adds overfitting noise.

\begin{table}[htbp]
\centering\scriptsize
\setlength{\tabcolsep}{3.5pt}
\begin{tabularx}{\textwidth}{l>{\hsize=1.35\hsize}Xr>{\hsize=0.80\hsize}X>{\hsize=0.85\hsize}X}
\toprule
Benchmark & Original human stance agreement (reported in source paper) & Targets & \multicolumn{2}{l}{Our 3-LLM target-taxonomy agreement (6 core fields)} \\
 &  &  & Item-weighted Fleiss' $\kappa$ & Mean pairwise agreement \\
\midrule
IBM Claim Stance & 5 annotators/claim; no $\kappa$ reported. Majority cluster consensus 98.5\%, exact target-boundary agreement 92.5\%, and 94.4\% of claims compatible with the semantic model \citep{bar-haim-etal-2017-stance}. & 30 & 0.834 (range 0.729--0.950) & 88.5\% (majority 89.2\%--100\%) \\
SemEval-2016 & $\geq 8$ crowd workers/tweet; no $\kappa$ reported. Raw agreement 73.1\%, rising to 81.85\% on final filtered set ($\geq 60\%$ consensus); target-of-opinion agreement 68.9\% \citep{mohammad-etal-2016-semeval}. & 6 & 0.852 (range 0.459--1.00) & 95.2\% (majority 100\%) \\
VAST & Krippendorff's $\alpha = 0.427$ (75\% raw agreement) on crowdsourced stance labels; no original topic taxonomy released \citep{allaway-mckeown-2020-zero}. & 759 & 0.304 (range $-0.045$--0.449) & 45.0\% (majority 70.0\%--85.5\%) \\
\bottomrule
\end{tabularx}
\caption{Comparison of the original human inter-annotator agreement on stance labels (reported in each benchmark paper) with our three-LLM agreement on text-free target metadata. Although the two tasks measure different dimensions, VAST's 759 open-vocabulary targets make both human stance annotation and text-free target tagging substantially harder.}
\label{tab:benchmark-iaa-context}
\end{table}

\begin{table}[htbp]
\centering\scriptsize
\setlength{\tabcolsep}{2.8pt}
\begin{tabular}{lrrrrrrrrr}
\toprule
 & \multicolumn{6}{c}{\textbf{Fleiss' $\kappa$ by core field (equal-per-target / item-weighted)}} & \multicolumn{3}{c}{\textbf{Out-of-sample Ridge \& stability}} \\
Benchmark & Domain & Axis & Arena & Salience & Kind & Group & Mean $\kappa$ & Median $\Delta R^2$ & Sign flips \\
\midrule
IBM Claim Stance (30) & .773/.736 & .853/.823 & .897/.938 & .746/.729 & .806/.826 & .914/.950 & .834 & $-.2738$ (0/20) & 17.1\% (6/35) \\
SemEval-2016 (6) & .852/.852 & .783/.891 & 1.00/1.00 & .438/.459 & .849/.912 & 1.00/1.00 & .852 & $-.0113$ (10/20) & 6.7\% (1/15) \\
VAST all (759) & .381/.449 & .288/.339 & .367/.434 & $-.021/-.045$ & .189/.249 & .332/.400 & .304 & $-.0011$ (9/20) & 60.0\% (21/35) \\
\quad VAST on-topic & -- & -- & -- & -- & -- & -- & -- & $-.0012$ (6/20) & -- \\
\quad VAST synthetic off-topic & -- & -- & -- & -- & -- & -- & -- & $+.0211$ (20/20) & -- \\
\bottomrule
\end{tabular}
\caption{Three-LLM target-taxonomy agreement across Claude Opus 4.6, Codex GPT-5.5, and Gemini 3.1 Pro (unique target counts in parentheses), alongside Ridge prediction and stability checks. The left columns report equal-per-target and item-weighted Fleiss' $\kappa$ across the six core fields plus item-weighted Mean $\kappa$; item-weighted pairwise six-field Cohen's $\kappa$ (Claude--Codex / Claude--Gemini / Codex--Gemini) is 0.889/0.822/0.790 on IBM, 0.797/0.952/0.749 on SemEval, and 0.478/0.260/0.279 on VAST. The right columns report median out-of-sample $\Delta R^2$ from adding target tags to the source-grouped Ridge model (positive count out of 20 cells in parentheses) and annotator sign-reversal rates across 85 axis-and-salience category-by-persona cells.}
\label{tab:taxonomy-agreement-ridge}
\end{table}

\begin{table}[p]
\centering\scriptsize
\renewcommand{\arraystretch}{0.95}
\setlength{\tabcolsep}{3.4pt}
\begin{tabular}{llrrrrrrr}
\toprule
Benchmark & Field and category & \shortstack[r]{Claude Opus 4.6\\count (share)} & \shortstack[r]{Codex GPT-5.5\\count (share)} & \shortstack[r]{Gemini 3.1 Pro\\count (share)} & \shortstack[r]{Unanimous\\(3/3 models)} & \shortstack[r]{Majority\\(2/3 models)} & \shortstack[r]{Single model\\(1/3 models)} & \shortstack[r]{Mean\\Jaccard} \\
\midrule
IBM & Axis / Cross-cutting & 3 (.10) & 4 (.13) & 2 (.07) & 2 & 1 & 1 & .639 \\
IBM & Axis / Economic & 5 (.17) & 5 (.17) & 7 (.23) & 5 & 0 & 2 & .810 \\
IBM & Axis / Political & 7 (.23) & 8 (.27) & 8 (.27) & 7 & 0 & 2 & .843 \\
IBM & Axis / Social & 15 (.50) & 13 (.43) & 13 (.43) & 12 & 2 & 1 & .863 \\
IBM & Salience / high & 13 (.43) & 14 (.47) & 12 (.40) & 12 & 1 & 1 & .903 \\
IBM & Salience / medium & 12 (.40) & 14 (.47) & 12 (.40) & 9 & 4 & 3 & .691 \\
IBM & Salience / low & 5 (.17) & 2 (.07) & 6 (.20) & 2 & 2 & 3 & .435 \\
\midrule
SemEval & Axis / Political & 2 (.33) & 2 (.33) & 2 (.33) & 2 & 0 & 0 & 1.00 \\
SemEval & Axis / Social & 4 (.67) & 4 (.67) & 3 (.50) & 3 & 1 & 0 & .833 \\
SemEval & Axis / Cross-cutting & 0 (.00) & 0 (.00) & 1 (.17) & 0 & 0 & 1 & .333 \\
SemEval & Salience / high & 5 (.83) & 6 (1.00) & 5 (.83) & 5 & 0 & 1 & .889 \\
SemEval & Salience / medium & 1 (.17) & 0 (.00) & 1 (.17) & 0 & 1 & 0 & .333 \\
\midrule
VAST & Axis / Cross-cutting & 9 (.01) & 36 (.05) & 14 (.02) & 0 & 2 & 55 & .023 \\
VAST & Axis / Economic & 50 (.07) & 56 (.07) & 58 (.08) & 11 & 30 & 71 & .260 \\
VAST & Axis / Political & 205 (.27) & 236 (.31) & 96 (.13) & 72 & 93 & 135 & .397 \\
VAST & Axis / Social & 463 (.61) & 337 (.44) & 207 (.27) & 151 & 195 & 164 & .468 \\
VAST & Axis / Unclear & 32 (.04) & 94 (.12) & 384 (.51) & 20 & 72 & 306 & .158 \\
VAST & Salience / high & 179 (.24) & 362 (.48) & 0 (.00) & 0 & 171 & 199 & .154 \\
VAST & Salience / medium & 222 (.29) & 298 (.39) & 375 (.49) & 24 & 232 & 359 & .202 \\
VAST & Salience / low & 326 (.43) & 5 (.01) & 0 (.00) & 0 & 2 & 327 & .002 \\
VAST & Salience / unclear & 32 (.04) & 94 (.12) & 384 (.51) & 20 & 72 & 306 & .158 \\
\midrule
\multicolumn{9}{@{}l}{\textbf{Optional multi-label fields: count of targets left empty (no secondary tag assigned)}} \\
IBM & Secondary domains & 10 & 6 & 22 & 5 & 6 & 11 & .394 \\
IBM & Secondary groups & 11 & 8 & 15 & 7 & 3 & 7 & .565 \\
SemEval & Secondary domains & 3 & 4 & 6 & 3 & 1 & 2 & .639 \\
SemEval & Secondary groups & 3 & 1 & 6 & 1 & 2 & 3 & .333 \\
VAST & Secondary domains & 458 & 759 & 759 & 458 & 301 & 0 & .736 \\
VAST & Secondary groups & 491 & 759 & 759 & 491 & 268 & 0 & .765 \\
\bottomrule
\end{tabular}
\caption{Category counts and shares (over unique targets) for broad political axis and political salience across Claude Opus 4.6, Codex GPT-5.5, and Gemini 3.1 Pro, together with the number of targets assigned each category by all three models (unanimous), two of three (majority), or a single model alone, plus mean pairwise Jaccard overlap. The bottom panel reports how many targets each model left empty (no secondary tag assigned) in the two optional multi-label fields, with the unanimous, majority, and single-model columns counting how many models left the same target empty; on VAST, Codex GPT-5.5 and Gemini 3.1 Pro left every secondary list empty.}
\label{tab:taxonomy-counts-app}
\end{table}

\end{document}